\documentclass{article}
\usepackage{iclr2027_conference,times}
\usepackage{amsmath}
\usepackage{hyperref}
\usepackage{amssymb,amsthm}
\usepackage{booktabs,graphicx,subcaption,enumitem,algorithm,tikz}
\usetikzlibrary{arrows.meta,calc}

\newtheorem{theorem}{Theorem}
\newtheorem{proposition}{Proposition}
\newtheorem{corollary}{Corollary}
\newtheorem{lemma}{Lemma}
\theoremstyle{definition}
\newtheorem{example}{Example}

\DeclareMathOperator*{\argmax}{arg\,max}
\DeclareMathOperator*{\argmin}{arg\,min}
\providecommand{\Reg}{\operatorname{Reg}}
\providecommand{\conv}{\operatorname{conv}}
\providecommand{\FY}{L_{\Psi}}

\title{Reflected Fenchel--Young Conformal Calibration for Decision-Aware Contextual Robust Optimization}

\author{
Lingjie Zhao \\
Department of Industrial Engineering \\
Tsinghua University \\
Beijing, China \\
\texttt{zhaolj25@mails.tsinghua.edu.cn}
\And
Hansheng Jiang \\
Rotman School of Management \\
University of Toronto \\
Toronto, Canada \\
\texttt{hansheng.jiang@rotman.utoronto.ca}
\And
Wei Qi \\
Department of Industrial Engineering \\
Tsinghua University \\
Beijing, China \\
\texttt{qiw@tsinghua.edu.cn}
}

\iclrfinalcopy
\begin{document}

\maketitle
\lhead{\strut}

\begin{abstract}
Conformal prediction is commonly used to construct uncertainty sets for contextual robust optimization. However, residual-based calibration can enlarge these sets in response to prediction errors that do not affect the optimal decision, inducing unnecessary conservatism. This motivates calibrating the regret of the nominal decision directly. However, we show that, under regularity conditions, minimizing worst-case regret over the resulting regret set uniquely recovers the nominal decision, so robust optimization leaves the decision unchanged. We address this limitation using reflected Fenchel--Young (FY) conformal scores for convex optimization with linear objective uncertainty.
The score provides a richer characterization of decision performance, admitting an exact decomposition into nominal regret, the suboptimality of the hindsight optimizer under the prediction, and a reflected stability gap. Split conformal calibration gives finite-sample marginal guarantees. We further characterize when the calibrated set improves worst-case regret and develop a master--pricing algorithm with optimality certificates. Experiments confirm the predicted self-centering phenomenon and show that reflected FY refinement improves decision quality over residual-based robust baselines in portfolio and real-data solar-grid allocation problems.
\end{abstract}

\section{Introduction}
\label{sec:intro}

Predictive models are increasingly embedded in modern decision-making systems. Under the common predict-then-optimize (PTO) paradigm, a predictive model maps contextual features to estimates of unknown problem parameters, which are then used in a deterministic optimization problem. This separation reflects the distinct forecasting and operational decision functions found in practice. However, point predictions alone do not quantify forecast uncertainty, and decisions optimized for those predictions can cause substantial regret when the parameters are realized.

\begin{figure}[htb]
  \centering
  \definecolor{fOneSlate}{RGB}{153,173,193}
  \definecolor{fOneMint}{RGB}{146,221,175}
  \definecolor{fOnePink}{RGB}{240,159,202}
  \definecolor{fOneYellow}{RGB}{239,231,120}
  \definecolor{fOneBlue}{RGB}{48,113,171}
  \definecolor{fOneRed}{RGB}{199,52,91}
  \definecolor{fOneGold}{RGB}{185,139,19}
  \resizebox{0.75\linewidth}{!}{\begin{tikzpicture}[
      x=1.10cm,y=1.10cm,
      font=\normalsize,
      line cap=round,line join=round,
      objective/.style={-{Latex[length=3.5pt,width=3.1pt]},line width=0.9pt},
      boundary/.style={black!85,line width=0.8pt},
      normal/.style={black!70,line width=0.65pt,dash pattern=on 2.5pt off 2pt},
      marker/.style={line width=0.4pt,black!60}
    ]
    \path[use as bounding box] (-1.05,-1.74) rectangle (11.45,3.62);
    \node[anchor=west,font=\bfseries] at (-0.85,3.48)
      {(a) Decision space};
    \node[anchor=west,font=\bfseries] at (5.48,3.48)
      {(b) Parameter space (reversed axes)};

    \coordinate (A) at (0,2.50);
    \coordinate (B) at (3.60,2.50);
    \coordinate (C) at (2.25,0);
    \coordinate (D) at (0,0.95);
    \pgfmathsetmacro{\bottomAngle}{atan2(2.25,0.95)}
    \pgfmathsetmacro{\rightAngle}{atan2(1.35,-2.5)}

    \path[fill=fOneYellow!65] (A) -- ++(90:0.76)
      arc[start angle=90,end angle=180,radius=0.76] -- cycle;
    \path[fill=fOnePink!52] (B) -- ++({\rightAngle-180}:0.80)
      arc[start angle={\rightAngle-180},end angle=90,radius=0.80] -- cycle;
    \path[fill=fOneMint!58] (D) -- ++(180:0.95)
      arc[start angle=180,end angle={\bottomAngle+180},radius=0.95] -- cycle;
    \path[fill=fOneSlate!58] (C) -- ++({\bottomAngle+180}:1.43)
      arc[start angle={\bottomAngle+180},end angle={\rightAngle+180},radius=1.43]
      -- cycle;

    \draw[normal] (A) -- ++(90:0.85);
    \draw[normal] (A) -- ++(180:0.88);
    \draw[normal] (B) -- ++(90:0.85);
    \draw[normal] (B) -- ++({\rightAngle-180}:0.90);
    \draw[normal] (D) -- ++(180:1.00);
    \draw[normal] (D) -- ++({\bottomAngle+180}:1.27);
    \draw[normal] (C) -- ++({\bottomAngle+180}:1.56);
    \draw[normal] (C) -- ++({\rightAngle+180}:1.55);
    \filldraw[fill=black!1,draw=black,line width=1pt]
      (A) -- (B) -- (C) -- (D) -- cycle;

    \draw[marker] ($(A)+(0,0.12)$) -- ++(0.12,0) -- ++(0,-0.12);
    \draw[marker] ($(B)+(0,0.12)$) -- ++(-0.12,0) -- ++(0,-0.12);
    \draw[marker] ($(D)+(-0.12,0)$) -- ++(0,0.12) -- ++(0.12,0);
    \draw[marker] ($(D)+(-0.04668,-0.11055)$)
      -- ++(0.11055,-0.04668) -- ++(0.04668,0.11055);
    \draw[marker] ($(C)+(-0.11055,0.04668)$)
      -- ++(-0.04668,-0.11055) -- ++(0.11055,-0.04668);
    \draw[marker] ($(C)+(0.05702,0.10559)$)
      -- ++(0.10559,-0.05702) -- ++(-0.05702,-0.10559);

    \node[font=\large] at (1.68,1.40) {$\mathcal X$};
    \node[below right,inner sep=4pt] at (A) {$x_A$};
    \node[below left,inner sep=4pt] at (B) {$x_B$};
    \fill (C) circle (1.55pt);
    \fill (D) circle (1.55pt);
    \node[above left,inner sep=2pt] at ($(C)+(-0.12,0.22)$) {$x_\theta$};
    \node[above left,inner sep=4pt] at (D) {$x_D$};

    \coordinate (leftHat) at (1.878,-1.116);
    \coordinate (leftStay) at (2.126,-1.116);
    \coordinate (leftSwitch) at (1.630,-1.116);
    \draw[black!65,line width=0.65pt] (leftHat) circle[radius=0.248];
    \draw[objective,fOneBlue] (C) -- (leftStay);
    \draw[objective,fOneGold] (C) -- (leftHat);
    \draw[objective,fOneRed] (C) -- (leftSwitch);
    \draw[objective,fOneRed] (D) -- ++(-0.620,-1.116)
      node[below right,inner sep=2pt] {$\widehat\theta^{\rm switch}$};
    \fill[fOneBlue] (leftStay) circle (1.3pt);
    \fill[fOneGold] (leftHat) circle (1.3pt);
    \fill[fOneRed] (leftSwitch) circle (1.3pt);
    \node[below,inner sep=2pt,fOneGold] at (1.878,-1.40) {$\theta$};
    \node[right,inner sep=3pt,fOneBlue] at (leftStay) {$\widehat\theta^{\rm stay}$};
    \node[left,inner sep=3pt,fOneRed] at (leftSwitch) {$\widehat\theta^{\rm switch}$};

    \begin{scope}[shift={(8.18,-0.30)},scale=1.20]
      \coordinate (fanTop) at ({0.95/2.25*2.83},2.83);
      \coordinate (fanLeft) at (-2.15,{1.35/2.5*2.15});
      \path[fill=fOneSlate!38]
        (0,0) -- (fanTop) -- (-2.15,2.83) -- (fanLeft) -- cycle;
      \path[fill=fOneMint!42]
        (0,0) -- (2.62,0) -- (2.62,2.83) -- (fanTop) -- cycle;
      \path[fill=fOnePink!44]
        (0,0) -- (fanLeft) -- (-2.15,-1.10) -- (0,-1.10) -- cycle;
      \path[fill=fOneYellow!65]
        (0,0) -- (0,-1.10) -- (2.62,-1.10) -- (2.62,0) -- cycle;
      \draw[black!30,line width=0.35pt]
        (-2.15,-1.10) rectangle (2.62,2.83);
      \draw[boundary] (0,0) -- (2.62,0);
      \draw[boundary] (0,0) -- (0,-1.10);
      \draw[boundary] (0,0) -- (fanTop);
      \draw[boundary] (0,0) -- (fanLeft);
      \node at (-0.77,1.17) {$x_{\widehat\theta^{\rm stay}}=x_\theta$};
      \node at (1.61,0.98) {$x_{\widehat\theta^{\rm switch}}=x_D$};
      \node at (-1.02,-0.52) {$x_B$};
      \node at (1.31,-0.55) {$x_A$};

      \coordinate (costHat) at (0.60,1.80);
      \coordinate (costStay) at (0.20,1.80);
      \coordinate (costSwitch) at (1.00,1.80);
      \fill[white,opacity=0.25] (costHat) circle[radius=0.40];
      \draw[black!80,line width=0.8pt,dash pattern=on 1.6pt off 1.2pt]
        (costHat) circle[radius=0.40];
      \draw[boundary] ({0.95/2.25*1.40},1.40)
        -- ({0.95/2.25*2.20},2.20);
      \draw[black!48,line width=0.55pt,densely dotted]
        (costStay) -- (costSwitch);
      \draw[objective,fOneBlue] (0,0) -- (costStay);
      \draw[objective,fOneGold] (0,0) -- (costHat);
      \draw[objective,fOneRed] (0,0) -- (costSwitch);
      \fill (0,0) circle (1.3pt) node[below left,inner sep=2pt] {$0$};
      \fill[fOneBlue] (costStay) circle (1.4pt);
      \fill[fOneGold] (costHat) circle (1.4pt);
      \fill[fOneRed] (costSwitch) circle (1.4pt);
      \node[above left,inner sep=3pt,fOneBlue] at (costStay) {$\widehat\theta^{\rm stay}$};
      \node[above,inner sep=4pt,fOneGold] at (costHat) {$\theta$};
      \node[above right,inner sep=3pt,fOneRed] at (costSwitch) {$\widehat\theta^{\rm switch}$};

      \node[anchor=east] at (2.68,2.48) {$\|\widehat\theta-\theta\|_2=r$};
      \draw[black!55,line width=0.45pt] (1.34,2.35) -- (0.89,2.08);

    \end{scope}
  \end{tikzpicture}}
  \caption{{Prediction-centered calibration fails to distinguish decision-sensitive regions.}
  The two predictions have the same $\ell_2$ score relative to $\theta$, but only $\widehat\theta^{\rm switch}$ changes the optimal decision.}
  \label{fig:l2-mismatch}
\end{figure}
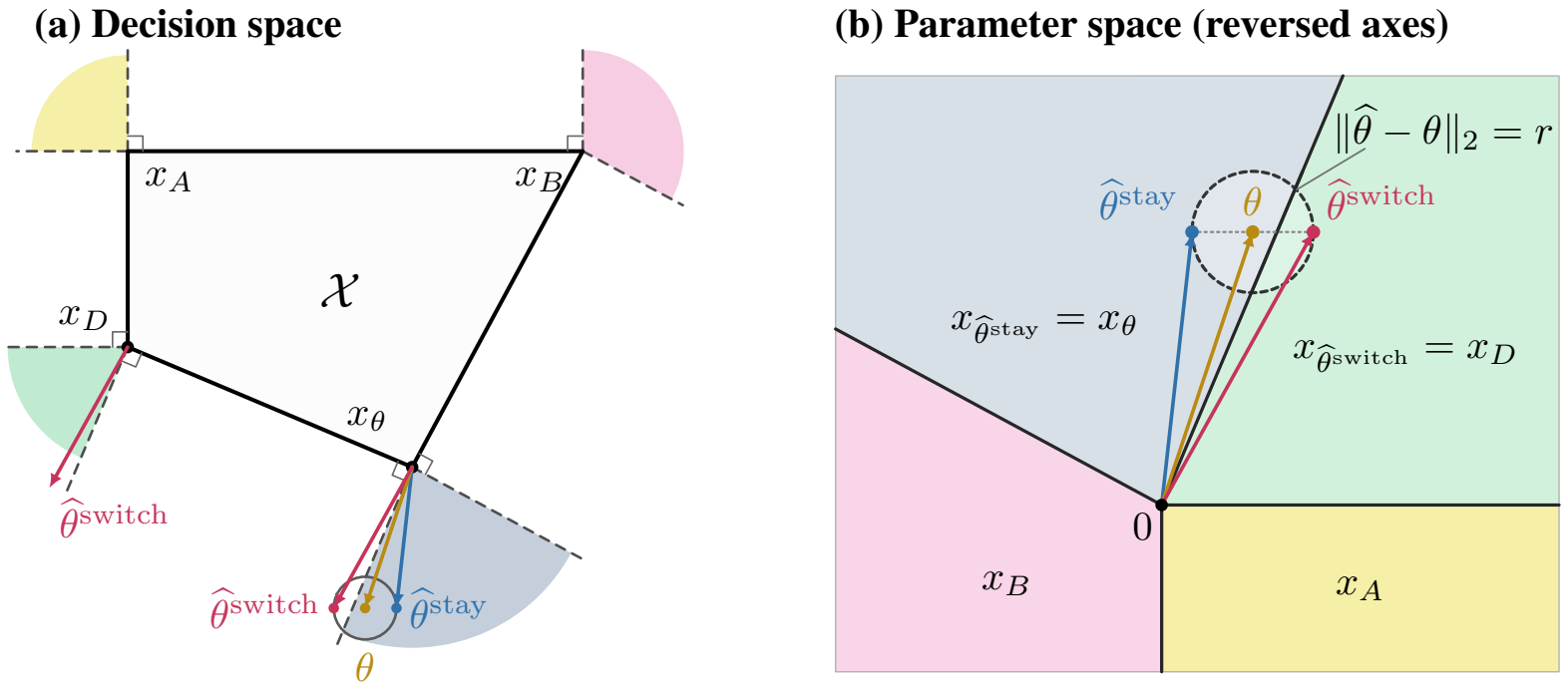

Robust optimization addresses this issue by optimizing against the worst-case realization in a prescribed uncertainty set \citep{ben2009robust}. Recent work on contextual robust optimization uses contextual information and predictive models to construct these sets. Many of these approaches use conformal prediction to obtain finite-sample marginal coverage under exchangeability, using a quantile of conformal scores evaluated on held-out calibration data \citep{angelopoulos2023conformal,shafer2008tutorial}. The score determines which parameter realizations enter the uncertainty set considered by the downstream optimization problem. Existing methods often calibrate prediction residuals or other prediction-centered discrepancies \citep{johnstone2021conformal,sun2023predict,patel2024conformal}. Scores based only on deviation from the predicted parameter $\widehat\theta$ do not distinguish errors by their effect on the decision. A large residual may leave the optimal decision unchanged, whereas a smaller perturbation can change the decision and incur substantial regret \citep{elmachtoub2022smart,smith2006optimizer}. Figure~\ref{fig:l2-mismatch} illustrates this mismatch for a linear optimization problem.

With the predictor held fixed, we ask how the calibration score can support both regret certification and refinement of the nominal decision through minimax-regret optimization. A direct alternative to residual-based calibration is to calibrate the realized regret of the nominal decision $\widehat x$, which measures its loss relative to the optimal decision under the realized parameters. Our first result shows that, under the stated regularity conditions, the full regret sublevel set is \emph{self-centering}: $\widehat x$ remains its unique minimax-regret solution. Thus, exact-regret calibration bounds nominal regret without changing the decision through reoptimization. This reveals a distinction between certifying a fixed decision and constructing uncertainty for choosing among alternative decisions.

We therefore consider two-sided information: both the regret of $\widehat x$ under the realized parameter $\theta$ and the suboptimality of the hindsight optimizer $x_\theta$ under the prediction $\widehat\theta$. We introduce a reflected Fenchel--Young (FY) score that incorporates these comparisons for convex optimization with uncertainty entering linearly in the objective. The score admits an exact three-gap decomposition: nominal regret, the reverse optimality gap of the hindsight optimizer under the prediction, and the regret of the nominal decision under a reflected parameter. For unregularized linear optimization, symmetric reflection ($\lambda=2$) recovers the SPO+ loss \citep{elmachtoub2022smart}. We calibrate the score using split conformal prediction and choose a decision by minimizing worst-case regret over the resulting uncertainty set. Our contributions are summarized as follows.

\begin{enumerate}
    \item {Self-centering and reflected decision-aware calibration:}
    We identify a structural limitation of exact-regret calibration: a full regret sublevel can provide a tight nominal certificate while uniquely retaining the nominal decision under minimax-regret optimization. We introduce a reflected FY score that augments exact regret with reverse-optimality and stability information, preserving additional decision-relevant geometry for robust optimization.

    \item {Guaranteed and certified robust refinement:}
    We establish finite-sample marginal regret guarantees for decisions obtained from the reflected FY set. We characterize when the nominal decision remains robust-optimal and when reoptimization strictly reduces worst-case regret over the same set, with quantitative bounds on this reduction. The outer minimization is convex, although finding worst-case parameters can require nonconvex optimization. We derive a finite-scenario representation and a master--pricing procedure with verifiable optimality certificates when global pricing bounds are available.

    \item {Empirical validation:}
    Experiments on a simplex allocation problem verify the predicted self-centering phenomenon and when reflected calibration enables refinement. Across synthetic portfolio and real-data solar-grid allocation problems, the reflected FY construction improves decision quality over residual-based robust baselines.
\end{enumerate}

\paragraph{Related work.}
Prediction-driven optimization uses contextual information to estimate unknown parameters before solving the corresponding optimization problem \citep{bertsimas2020predictive,liu2021time}. However, predictive accuracy need not translate into decision quality: small prediction errors can change the optimal decision and lead to substantial regret \citep{smith2006optimizer}. The smart predict-then-optimize framework trains predictors for linear optimization using the convex SPO+ surrogate for decision regret \citep{elmachtoub2022smart}. Related work studies risk guarantees and calibration \citep{ho-nguyen2022risk}, as well as integrated estimation--optimization formulations \citep{qi2026integrated}. Decision-focused learning pursues this objective through differentiable optimization \citep{donti2017task,wilder2019melding}, ranking losses aligned with downstream cost \citep{mandi2022decision}, and solver-free or robust-constraint surrogates \citep{berden2025solverfree,im2025smart}. Complementary work debiases policy-performance estimates to guide policy selection \citep{gupta2024debiasing}.
These approaches primarily modify how the predictor is trained. Our work keeps the predictor fixed and constructs decision-aware uncertainty sets for the downstream robust optimization problem.

Conformal prediction provides finite-sample marginal coverage under exchangeability \citep{shafer2008tutorial,angelopoulos2023conformal}, with extensions to risk control \citep{angelopoulos2024conformal}. In contextual robust optimization, uncertainty sets are calibrated from prediction residuals \citep{johnstone2021conformal,sun2023predict} or learned through downstream decision loss \citep{chenreddy2024end,yeh2025endtoend}. Related applications include robustness control, decision risk assessment, and inverse optimization \citep{hu2026conformal,zhou2026conformalized,lin2024conformal}. Other work asks how prediction sets should serve decisions: \citet{cortes-gomez2025utility} optimize their downstream costs, \citet{kiyani2025decision} derive max--min policies for risk-averse decisions, and \citet{wang2026optimal} minimize worst-case expected loss while accounting for outcomes outside the set. We study how the calibration score affects the resulting decision, showing why nominal-regret calibration can leave it unchanged and how the reflected Fenchel--Young score permits worst-case regret refinement.

Fenchel--Young losses connect regularized prediction with convex conjugacy \citep{blondel2020learning} and have been used in inverse optimization \citep{li2026fenchel,sakaue2025revisiting}. The related literature on Bregman centers provides dual representations for finite sets \citep{nock2005fitting} and characterizes optimality through active farthest points under Legendre assumptions \citep{bauschke2010klee}. We extend these characterizations to nonsmooth objectives and constrained decisions, and use them to study when reflected-FY calibration supports minimax-regret refinement.

\section{From Exact Regret to Reflected Fenchel--Young Calibration}
\label{sec:reflected_FY}

\subsection{Problem Setup and Preliminaries}
Let $\mathcal{Z}$ denote the context space and $\Theta$ the uncertain parameter space. The context $z$ contains the model inputs known at decision time, and a fixed predictor gives $\widehat\theta(z)=\widehat f(z)$. We consider contextual convex optimization problems in which uncertainty enters linearly in the objective, while known convex regularization and feasibility constraints are collected in a proper, closed, convex function $\Psi_z$:
\begin{equation}
  x_\theta(z)\in\argmax_x
  \{\langle\theta,x\rangle-\Psi_z(x)\},\qquad
  \Psi_z^*(\theta)=\sup_x\{\langle\theta,x\rangle-\Psi_z(x)\}.
  \label{eq:conjugate}
\end{equation}
This formulation covers many standard models, including linear programs ($\Psi=I_{\mathcal X}$), regularized allocation problems, and constrained quadratic programs, while feasibility can be encoded by an indicator term in $\Psi$ \citep{boyd2004convex}. The conjugate $\Psi^*_z$ is the optimal-value function, and Predict-then-Optimize (PTO) simply implements the nominal decision $\widehat x(z):=x_{\widehat\theta}(z)$.

\paragraph{Split conformal calibration.}
We use split conformal prediction to construct the uncertainty sets \citep{angelopoulos2023conformal}. Fix the predictor $\hat{f}$ and the conformal score $s(z,\theta)$ measuring the discrepancy, and evaluate the score on held-out calibration pairs: $s_i:=s(z_i,\theta_i), i\in[n]$, with order statistics $s_{(1)}\le\cdots\le s_{(n)}$. For a miscoverage level $\alpha\in(0,1)$, set
\begin{equation}
    k = \left\lceil (n+1)(1-\alpha) \right\rceil,\qquad
    \eta_\alpha := s_{(k)},\qquad
    s_{(n+1)} := +\infty.
    \label{eq:cp}
\end{equation}
If the calibration and test pairs are exchangeable, the standard results give $\mathbb{P}\{s(z_\text{test},\theta_\text{test})\le\eta_\alpha\}\ge1-\alpha$, so the sublevel set $\{\theta:s(z,\theta)\le\eta_\alpha\}$ is a valid $(1-\alpha)$-uncertainty set. The score determines both the shape of the set and its relevance to the downstream decision.

\paragraph{Fenchel--Young gaps.}
We express decision suboptimality through the Fenchel--Young gap \citep{blondel2020learning} in this paper:
\begin{equation}
  L_{\Psi_z}(u;x):=\Psi_z^*(u)+\Psi_z(x)-\langle u,x\rangle\ge0.
  \label{eq:fy-gap}
\end{equation}
For $u\in \operatorname{dom} \Psi^*_z$ and $x\in \operatorname{dom} \Psi_z$, this gap measures the suboptimality of the decision $x$ under parameter $u$ and is zero exactly when $x$ is optimal. We write $\Reg_z(x;\theta):=L_{\Psi_z}(\theta;x)$ for the realized regret of any feasible decision $x$.

\subsection{Exact-Regret Calibration Certifies but Can Preclude Refinement}
Fix a context $z$ and abbreviate $\Psi=\Psi_z$, $\Reg=\Reg_z$, $\widehat\theta=\widehat\theta(z)$, and $x_\theta=x_\theta(z)$. The nominal decision has realized regret
\begin{equation}
  \Reg(\widehat x;\theta)
  =\bigl[\langle\theta,x_\theta\rangle-\Psi(x_\theta)\bigr]
   -\bigl[\langle\theta,\widehat x\rangle-\Psi(\widehat x)\bigr]
  =\FY(\theta;\widehat x).
  \label{eq:regret}
\end{equation}
For an unregularized linear program, it reduces to $\langle\theta,x_\theta-\widehat x\rangle$.
Therefore, a direct approach is to use the nominal regret in \eqref{eq:regret} as the conformal score. The split conformal calibration then bounds the nominal regret by $\eta_\alpha$ with marginal probability at least $1-\alpha$. We ask whether minimizing worst-case regret over this regret set can improve on $\hat{x}$.

\begin{theorem}[Self-centering of exact-regret conformal sets]
\label{thm:self-centering}
For $\eta>0$, let $B_\eta(\widehat\theta):=\{\theta:L_\Psi(\theta;\widehat x)\le\eta\}$ be the full regret sublevel over the entire positive-dimensional effective parameter space. Suppose either (i) $\Psi^*$ is differentiable at $\widehat\theta$, $B_\eta(\widehat\theta)$ is compact with $\widehat\theta$ in its interior, and $\Psi^*$ is finite and continuous on a neighborhood of this set; or (ii) $\Psi=I_{\mathcal X}$ for a compact convex decision set $\mathcal X$. Then
\begin{equation}
  \argmin_{x\in\operatorname{dom}\Psi}
  \sup_{\theta\in B_\eta(\widehat\theta)}\FY(\theta;x)
  =\{\widehat x\},
  \qquad
  \sup_{\theta\in B_\eta(\widehat\theta)}
  \FY(\theta;\widehat x)=\eta.
  \label{eq:self-centering}
\end{equation}
\end{theorem}
\paragraph{Proof sketch.}
For each $x\ne\widehat x$, an opposing boundary parameter in case (i), or ray scaling for LPs, yields $L_\Psi(\theta;x)>\eta$. Since $\widehat x$ has worst-case regret $\eta$, it is uniquely optimal.

Theorem~\ref{thm:self-centering} answers this question negatively: \eqref{eq:self-centering} identifies $\widehat x$ as the unique minimax-regret decision and gives worst-case regret $\eta$. To understand whether this limitation stems from a conservative nominal certificate, we next ask whether another set with the same coverage can give a tighter nominal regret bound.

\begin{proposition}[Nominal regret certification]
\label{prop:certification_tradeoff}
Fix a context and let $\theta$ follow its conditional distribution. Define $\eta^*:=q_{1-\alpha}\!\left(\Reg(\widehat x;\theta)\right)$, where $q_{1-\alpha}(Y):=\inf\{t:\mathbb P(Y\le t)\ge1-\alpha\}$ is the left quantile.
For every Borel set $U$ satisfying $\mathbb P(\theta\in U)\ge1-\alpha$, we have $\sup_{\theta\in U}\Reg(\widehat x;\theta)\ge\eta^*$. Equality is attained by $U=\{\theta:\Reg(\widehat x;\theta)\le\eta^*\}$.
A nondecreasing transformation of nominal regret produces open or closed regret sublevels. At positive finite cutoffs satisfying Theorem~\ref{thm:self-centering}, these sets retain the same minimax-regret decision.
\end{proposition}

Together, Theorem~\ref{thm:self-centering} and Proposition~\ref{prop:certification_tradeoff} distinguish nominal certification from decision refinement: in the fixed-context population comparison, an exact-regret sublevel attains the smallest nominal certificate, yet under the conditions of Theorem~\ref{thm:self-centering}, reoptimization over that set uniquely retains $\widehat x$. This motivates retaining decision comparisons beyond nominal regret alone.

\subsection{Decision-Aware Calibration with the Reflected Fenchel--Young Score}

The self-centering result motivates examining both sides of the decision comparison. Nominal regret $\Reg(\widehat x;\theta)$ measures how $\widehat x$ performs under $\theta$; the reverse comparison asks how the hindsight optimizer $x_\theta$ performs under the prediction $\widehat\theta$. We measure the latter by the \emph{reverse gap}, $\FY(\widehat \theta;x_\theta)$.

To retain both comparisons, we consider their weighted sum $\Reg(\widehat x;\theta)+\lambda\FY(\widehat\theta;x_\theta)$. This combines two FY gaps, so we seek a single (scaled) FY gap that upper-bounds this sum. Using optimality of $\widehat x$ and $x_\theta$, we obtain

\begin{equation}
\begin{aligned}
\Reg(\widehat x;\theta)
+\lambda L_\Psi(\widehat\theta;x_\theta)&=
\langle\lambda\widehat\theta-\theta,\widehat x-x_\theta\rangle
-(\lambda-1)\bigl[\Psi(\widehat x)-\Psi(x_\theta)\bigr]\\
&=
(\lambda-1)\bigl[
L_\Psi(r_\lambda;x_\theta)
-L_\Psi(r_\lambda;\widehat x)
\bigr],
\end{aligned}
\end{equation}
where matching the coefficients in the FY comparison gives
\begin{equation}
    r_\lambda(\theta,\widehat\theta)
    :=\frac{\lambda\widehat\theta-\theta}{\lambda-1}
      =\widehat\theta+
       \frac{\widehat\theta-\theta}{\lambda-1},
\label{eq:reflected-comparison}
\end{equation}
when $\lambda>1$. This reflection in \eqref{eq:reflected-comparison} is unique within this coefficient-matched FY comparison. Since the subtracted gap $L_\Psi(r_\lambda;\widehat x)$ is nonnegative, the single scaled gap $(\lambda-1)L_\Psi(r_\lambda;x_\theta)$ provides the desired upper bound. We therefore use it as our conformal score and call it the \emph{reflected FY score}. We call $\theta$ admissible if $\Psi^*_z(\theta)$ and $\Psi^*_z(r_\lambda)$ are finite and the optimum at $\theta$ is attained by the selected $x_\theta$. For admissible $\theta$, define the reflected FY score and the corresponding conformal set by
\begin{equation}
    S_\lambda(\theta,\widehat\theta)
    :=(\lambda-1)L_\Psi(r_\lambda;x_\theta),
    \qquad
    \mathcal U_{\lambda,\eta}(\widehat\theta)
    :=\{\vartheta\in\Theta:
    S_\lambda(\vartheta,\widehat\theta)\le\eta\}.
    \label{eq:reflected-score}
\end{equation}
Here $\eta\ge0$ is a score threshold. When context varies, write $S_{\lambda,z}$ and $\mathcal U_{\lambda,\eta,z}$ for the score and set formed with $\Psi_z$. Conformal calibration uses $s(z,\theta)=S_{\lambda,z}(\theta,\widehat f(z))$ to select $\eta_{\alpha,\lambda}$. The following decomposition identifies the additional decision gap introduced by this upper bound.

\begin{theorem}[Three-gap decomposition]
\label{thm:three-gap}
For every admissible $\theta$,
\begin{equation}
  S_\lambda(\theta,\widehat\theta)
  =\underbrace{\Reg(\widehat x;\theta)}_{\text{nominal regret}}
  +\lambda\underbrace{L_\Psi(\widehat\theta;x_\theta)}_{\text{reverse gap}}
  +(\lambda-1)\underbrace{\FY(r_\lambda;\widehat x)}_{\text{reflected stability gap}}.
  \label{eq:three-gap}
\end{equation}
If $\Psi^*$ is differentiable at $\theta$, the score equals $\lambda-1$ times the Bregman divergence generated by $\Psi^*$ with ordered arguments $(r_\lambda,\theta)$.
\end{theorem}

\begin{figure}[htb]
  \centering
  \definecolor{threeRed}{RGB}{177,46,44}
  \definecolor{threeBlue}{RGB}{36,96,147}
  \definecolor{threeGreen}{RGB}{47,117,54}
  \definecolor{threePurple}{RGB}{111,65,150}
  \resizebox{0.85\linewidth}{!}{\begin{tikzpicture}[
      x=1cm,y=1cm,font=\scriptsize,
      line cap=round,line join=round,
      reflectionarrow/.style={-{Latex[length=3.4pt,width=3pt]},line width=0.8pt},
      gapcell/.style={rounded corners=2pt,line width=0.55pt},
      gapname/.style={font=\scriptsize,inner sep=0pt}
    ]
    \path[use as bounding box] (-0.10,0.3) rectangle (11.48,2.90);
    \node[anchor=west,font=\footnotesize\bfseries] at (0,2.74)
  {(a) Reflection pattern};

    \begin{scope}[yshift=-0.20cm]
    \draw[black!70,line width=0.65pt] (0.08,1.36) -- (4.20,1.36);

    \draw[reflectionarrow,threeRed] (0.49,1.70) -- (2.01,1.70);
    \draw[reflectionarrow,threePurple] (2.23,1.70) -- (3.75,1.70);

    \node[threeRed] at (1.25,2.05) {$\widehat\theta-\theta$};
    \node[threePurple] at (2.99,2.09)
      {$\displaystyle\frac{\widehat\theta-\theta}{\lambda-1}$};

    \filldraw[draw=threeRed,fill=threeRed!10,line width=0.85pt]
      (0.38,1.36) circle[radius=2.4pt];
    \filldraw[draw=threeBlue,fill=threeBlue!10,line width=0.85pt]
      (2.12,1.36) circle[radius=2.4pt];
    \filldraw[draw=threePurple,fill=threePurple!10,line width=0.85pt]
      (3.86,1.36) circle[radius=2.4pt];

    \node[threeRed] at (0.38,1.08) {$\theta$};
    \node[threeBlue] at (2.12,1.08) {$\widehat\theta$};
    \node[threePurple] at (3.86,1.08) {$r_\lambda$};
    \end{scope}

    \begin{scope}[xshift=0.35cm]
    \node[anchor=west,font=\footnotesize,inner xsep=0pt] at (4.66,2.74)
      {\resizebox{6.41cm}{!}{\textbf{(b) Fenchel--Young gaps}\enspace
        {\scriptsize $S_\lambda(\theta,\widehat\theta)=(\lambda-1)\FY(r_\lambda;x_\theta)$}}};

    \node[threeRed] at (6.20,2.34) {$\theta$};
    \node[threeBlue] at (8.17,2.34) {$\widehat\theta$};
    \node[threePurple] at (10.14,2.34) {$r_\lambda$};
    \node[anchor=east] at (5.05,1.70) {$x_\theta$};
    \node[anchor=east] at (5.05,0.79) {$\widehat x$};

    \draw[gapcell,draw=threeRed!35,fill=threeRed!3]
      (5.27,1.30) rectangle (7.13,2.10);
    \draw[gapcell,draw=threeBlue,fill=threeBlue!8]
      (7.24,1.30) rectangle (9.10,2.10);
    \draw[gapcell,draw=threePurple,fill=threePurple!8]
      (9.21,1.30) rectangle (11.07,2.10);
    \draw[gapcell,draw=threeRed,fill=threeRed!8]
      (5.27,0.38) rectangle (7.13,1.21);
    \draw[gapcell,draw=threeBlue!35,fill=threeBlue!3]
      (7.24,0.38) rectangle (9.10,1.21);
    \draw[gapcell,draw=threePurple,fill=threePurple!8]
      (9.21,0.38) rectangle (11.07,1.21);

    \node[black!65] at (6.20,1.70) {$0$};
    \node[threeBlue] at (8.17,1.80) {$L_\Psi(\widehat\theta;x_\theta)$};
    \node[gapname,threeBlue] at (8.17,1.45) {Reverse gap};
    \node[black!65] at (10.14,1.70) {$0$};
    \node[threeRed] at (6.20,0.89) {$\Reg(\widehat x;\theta)$};
    \node[gapname,threeRed] at (6.20,0.53) {Regret};
    \node[black!65] at (8.17,0.79) {$0$};
    \node[threePurple] at (10.14,0.89) {$\FY(r_\lambda;\widehat x)$};
    \node[gapname,threePurple] at (10.14,0.53) {Stability gap};
    \end{scope}
  \end{tikzpicture}}
  \caption{Reflection pattern and the three-gap identity.}
  \label{fig:reflection-three-gaps}
\end{figure}
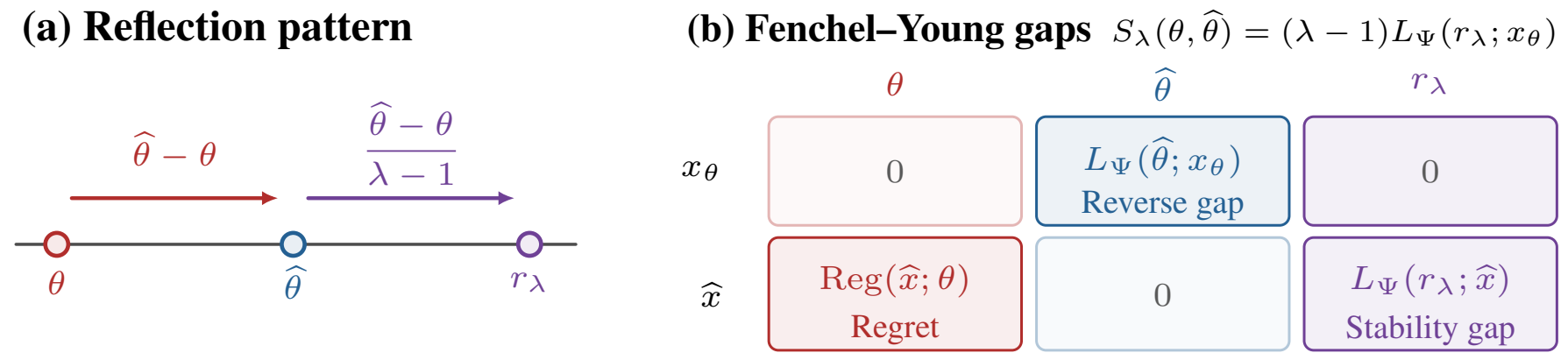

All three gaps are nonnegative. The reflection places $\theta$ and $r_\lambda$ on opposite sides of the prediction $\widehat\theta$. Accordingly, the nominal regret $L_\Psi(\theta;\widehat x)$ and the reflected stability gap $L_\Psi(r_\lambda;\widehat x)$ assess the same nominal decision under parameter deviations in opposite directions. The reverse gap $L_\Psi(\widehat\theta;x_\theta)$, in turn, measures the opportunity cost of adopting the hindsight decision under the prediction. The nominal-regret term underlies regret certification, while the reverse-gap term also restricts the hindsight optimizers admitted by the calibrated set, as quantified by the localization bound below and the screening rule in Corollary~\ref{cor:reverse-gap-screening}.

\paragraph{Reflection geometry and the connection to SPO+ loss.}
Equation~\eqref{eq:reflected-comparison} reveals a scaled reflection structure in the FY construction:
$r_\lambda-\widehat\theta=-(\theta-\widehat\theta)/(\lambda-1)$.
Thus, $\lambda$, introduced as the relative weight of the reverse gap, also determines how far the reflected parameter extends on the opposite side of the prediction.
At $\lambda=2$, $r_2=2\widehat\theta-\theta$, so the reflection is symmetric about the prediction (Figure~\ref{fig:reflection-three-gaps}).
For linear optimization, this special case of $\lambda=2$ recovers SPO+, the convex surrogate of decision regret used to train predictors in \citet{elmachtoub2022smart}.

\begin{corollary}[Reduction to the SPO+ loss]
\label{cor:spo-plus}
Consider the linear program $\min_{x\in \mathcal{X}}c^\top x$ with compact feasible set $\mathcal{X}$, realized cost vector $c$, and prediction $\hat{c}$. For $\Psi=I_{\mathcal X}$ (the indicator of $\mathcal{X}$), $\theta=-c$ and $\widehat\theta=-\widehat c$, the same optimizer selection in both losses gives
\begin{equation}
    S_2(-c,-\widehat c)=\ell_{\mathrm{SPO+}}(\widehat c,c).
    \label{eq:spo-plus-reflection}
\end{equation}
This algebraic identity also holds for nonconvex $\mathcal{X}$.
\end{corollary}

The symmetric choice $\lambda=2$ also has a local interpretation. When $\Psi^*$ is twice continuously differentiable near $\widehat\theta$, the local quadratic coefficient of $S_\lambda$ is proportional to $\lambda^2/(\lambda-1)$, which is uniquely minimized at $\lambda=2$ (Appendix~\ref{app:coefficient-matching}). Thus, $\lambda=2$ provides a principled default, while other values of $\lambda>1$ may be selected on a separate tuning split and fixed before conformal calibration.

The nonnegative decomposition in \eqref{eq:three-gap} allows a single conformal coverage event to control all three gaps simultaneously. Corollary~\ref{cor:s4-policy-transfer} subsequently transfers the resulting regret certificate to the robust decision.

\begin{theorem}[Joint conformal decision guarantee]
\label{thm:joint-conformal}

Let $\eta_{\alpha,\lambda}$ be the standard conformal threshold in \eqref{eq:cp} computed from $n$ calibration scores. Suppose the predictor, $\lambda$, and score are fixed before calibration, and the calibration and test pairs $(z,\theta)$ are exchangeable. Then
\[
\mathbb P\!\left\{
S_\lambda(\theta_{\rm test},\widehat\theta_{\rm test})
\le \eta_{\alpha,\lambda}\right\}
\ge\frac{\lceil(n+1)(1-\alpha)\rceil}{n+1}
\ge 1-\alpha.
\]

At the test context, let $\widehat x=x_{\widehat\theta_{\rm test}}$ and $r_\lambda=r_\lambda(\theta_{\rm test},\widehat\theta_{\rm test})$. If $\eta_{\alpha,\lambda}<\infty$ almost surely, the following bounds hold simultaneously with the same probability:
\begin{equation}
  \Reg(\widehat x;\theta_{\rm test})
    \le\eta_{\alpha,\lambda},
  \qquad
  L_\Psi(\widehat\theta_{\rm test};x_{\theta_{\rm test}})
    \le\frac{\eta_{\alpha,\lambda}}{\lambda},
  \qquad
  \FY(r_\lambda;\widehat x)
    \le\frac{\eta_{\alpha,\lambda}}{\lambda-1}.
  \label{eq:joint-components}
\end{equation}

\end{theorem}

When $\Psi$ is $\mu$-strongly convex with respect to $\|\cdot\|$ uniformly across contexts and $\eta_{\alpha,\lambda}<\infty$ almost surely, the coverage event also implies:
\begin{equation}
  \|x_{\theta_{\rm test}}-\widehat x\|
  \le
  \sqrt{\frac{2\eta_{\alpha,\lambda}}{\lambda\mu}}.
\end{equation}
The localization bound depends on the ratio $\eta_{\alpha,\lambda}/\lambda$ rather than on the score threshold alone. The appendix extends this bound to more general growth conditions on the reverse optimality gap.

\section{Robust Refinement with Conformal Fenchel--Young Sets}
\label{sec:refinement}

We now use the calibrated sets in \eqref{eq:reflected-score} to choose a decision $x$. A standard robust formulation maximizes the worst-case objective value over the uncertainty set. Instead, we minimize worst-case regret, comparing each decision with the optimum under the same parameter realization, as formalized in \eqref{eq:robust-center-problem}. We first establish the marginal regret guarantee for the resulting decision, then characterize when reoptimization improves on $\widehat x$ over the same set, quantify this gain, and develop a solution procedure with optimality certificates.

\subsection{The Induced Robust Optimization Problem}
\label{sec:induced_robust_problem}
Fix a context $z$, its prediction $\hat{\theta}=\hat{f}(z)$, and a finite threshold $\eta\ge0$, and write $U:=\mathcal U_{\lambda,\eta}(\widehat\theta)$. For a decision $x$, define its worst-case regret and the optimal robust value as
\begin{equation}
    \rho_U(x):=\sup_{\theta\in U}L_\Psi(\theta;x),
    \qquad
    R^*(U):=\inf_{x\in\operatorname{dom}\Psi}\rho_U(x).
    \label{eq:robust-center-problem}
\end{equation}

We write $\rho_{U,z}$ and $R_z^*(U)$ when context varies; the fixed-context analysis uses $\rho_U$ and $R^*(U)$. The three-gap identity bounds the nominal decision:
\begin{equation}
  R^*(U)\le\rho_U(\widehat x)\le\eta.
  \label{eq:nominal-upper-bound}
\end{equation}
We next examine whether this minimization is convex and whether its optimizer retains the marginal regret guarantee.

\begin{proposition}
\label{prop:convex-robust-center}
For every nonempty $U\subseteq\operatorname{dom}\Psi^*$, the function $\rho_U$ is convex in $x$ and, for every $x\in\operatorname{dom}\Psi$, satisfies $  \rho_U(x)=\rho_{\conv(U)}(x)$. Consequently, $R^*(U)=R^*(\conv(U))$.
\end{proposition}

\begin{corollary}[Marginal regret guarantee]
\label{cor:s4-policy-transfer}
Under the assumptions of Theorem~\ref{thm:joint-conformal}, suppose that $\eta_{\alpha,\lambda}<\infty$ almost surely. Let $U_z=\mathcal U_{\lambda,\eta_{\alpha,\lambda},z}(\widehat f(z))$ and let $x^{\rm rob}(z)$ be an exact robust optimizer. If the worst-case value is measurable in the context $z$ and the calibration data, then
\begin{equation}
 \mathbb P\!\left\{
 L_{\Psi_{z_\text{test}}}(\theta_\text{test};x^{\rm rob}(z_\text{test}))
 \le R_{z_\text{test}}^*(U_{z_\text{test}})\le\eta_{\alpha,\lambda}\right\}\ge1-\alpha.
 \label{eq:s4-policy-transfer}
\end{equation}
\end{corollary}

The guarantee bounds the realized shortfall from the hindsight optimum of the modeled objective. The uncertainty set $U$ need not be convex for the outer minimization to be convex or for the marginal guarantee to hold. In practice, exact optimization is not essential: a certified $\varepsilon$-suboptimal feasible policy inherits the same marginal regret guarantee with threshold $\eta_{\alpha,\lambda}+\varepsilon$ (Appendix~\ref{app:basic-certificate}). The main computational difficulty is evaluating $\rho_U(x)$ over the generally nonconvex set $U$.

\subsection{When Is Robustification Necessary?}
\label{sec:robustification-necessary}

We first ask whether the nominal decision $\widehat x$ already minimizes worst-case regret over the calibrated set. Assume that $U$ is compact and that $\Psi^*$ is finite and continuous on $U$. Let $W_U(x):=\argmax_{\theta\in U}\FY(\theta;x)$ denote the active worst-case parameters for decision $x$.

\begin{theorem}[Robust optimality]
\label{thm:active-hull}
Under the preceding assumptions, for every $x\in\operatorname{dom}\Psi$,
\begin{align}
  \partial \rho_U(x)
  &=\partial\Psi(x)-\conv W_U(x),
  \label{eq:active-subgradient}
  \\
  x\in\argmin \rho_U
  &\Longleftrightarrow
  \partial\Psi(x)\cap\conv W_U(x)\ne\varnothing.
  \label{eq:active-optimality}
\end{align}
If $\Psi$ is differentiable at $\widehat x$, nominal optimality gives $\nabla\Psi(\widehat x)=\widehat\theta$, and the condition reduces to $\widehat\theta\in\conv W_U(\widehat x)$.
\end{theorem}

Positive worst-case regret does not by itself justify changing the nominal decision. What matters is whether the active worst-case parameters in $W_U(\widehat x)$ can be balanced to satisfy the nominal first-order optimality condition in (\ref{eq:active-optimality}). We measure the failure of this condition by the movement residual
\begin{equation}
  \mathfrak M(\widehat x;U):=\operatorname{dist}_*
  \bigl(\partial\Psi(\widehat x),
        \conv W_U(\widehat x)\bigr),
  \label{eq:movement-residual}
\end{equation}
where $\rm{dist}_*$ denotes distance under the dual norm $\|\cdot\|_*$.
Under the stated assumptions, $\mathfrak M(\widehat x;U)=0$ if and only if the nominal decision is robust-optimal. We next ask how many active scenarios suffice to certify optimality and how the residual measures the rate of local descent.

\begin{corollary}[Finite screening and local descent]
\label{cor:s4-screening-descent}
Under the assumptions of Theorem~\ref{thm:active-hull}, the nominal decision is robust-optimal if and only if there exist $\theta^1,\ldots,\theta^k\in W_U(\widehat x)$ and weights $p_i\ge0$ with $\sum_i p_i=1$ such that
\[
    \sum_{i=1}^k p_i\theta^i\in\partial\Psi(\widehat x).
\]
The certificate can be chosen with $k\le\dim\bigl(\operatorname{aff}W_U(\widehat x)\bigr)+1$ active parameters.
If $\Psi$ is finite on a relative neighborhood of $\widehat x$ within the feasible affine hull, then the one-sided directional derivative of $\rho_U$ satisfies
\begin{equation}
    \min_{\|v\|\le 1}\rho'_U(\widehat x;v) = -\mathfrak M(\widehat x;U).
    \label{eq:s4-steepest-descent}
\end{equation}
\end{corollary}

\begin{corollary}[Reverse-gap screening]
\label{cor:reverse-gap-screening}
For a discrete or linear program, suppose $L_\Psi(\widehat\theta;x_\theta)\ge\Gamma>0$ for every admissible selected optimizer $x_\theta\ne\widehat x$. Then $\eta\le\lambda\Gamma$ implies $\rho_U(\widehat x)=0$.
\end{corollary}

The preceding results determine whether the nominal decision already minimizes worst-case regret over $U$. We next use the same movement residual to characterize whether reoptimization has strictly positive value and to quantify the possible reduction.

\subsection{The Value of Robustification}
\label{sec:value-robustification}

We now ask how much can be gained through robustifying the problem. For $\rho_U(\widehat x)<\infty$, define $\mathcal G_{\rm rob}(U):=\rho_U(\widehat x)-R^*(U)$ as the reduction in worst-case regret obtained by optimizing over the same uncertainty set rather than retaining the nominal decision $\hat{x}$.

\begin{proposition}[Value of robustification]
\label{prop:value-robustification}
Under the assumptions of Theorem~\ref{thm:active-hull}, $\mathcal G_{\rm rob}(U)>0$ if and only if $\mathfrak M(\widehat x;U)>0$. If $\Psi$ is $\mu$-strongly convex in $\|\cdot\|$, the robust decision $x^{\rm rob}$ is unique and
\begin{equation}
  \frac{\mu}{2}\|x^{\rm rob}-\widehat x\|^2
  \le \mathcal G_{\rm rob}(U)
  \le \frac{\mathfrak M(\widehat x;U)^2}{2\mu}.
  \label{eq:robustification-value-bounds}
\end{equation}
\end{proposition}

Proposition~\ref{prop:value-robustification} shows that this same imbalance also determines whether robustification has strictly positive value. For a fixed strong-convexity modulus $\mu$, a small movement residual $\mathfrak M(\widehat x;U)$ leaves little room for reducing worst-case regret. Conversely, a large change from $\hat{x}$ to $x^\mathrm{rob}$ must be accompanied by a correspondingly large reduction over the same set.

The gain from optimization is distinct from the conservatism of the uncertainty set itself. For a fixed-context population comparison, let $U_\lambda$ have coverage at least $1-\alpha$ under the distribution of $\theta\mid z$, and let $\eta^*$ be the nominal-regret quantile in Proposition~\ref{prop:certification_tradeoff}. Define the nominal certificate cost $C_\lambda=\rho_{U_\lambda}(\widehat x)-\eta^*\ge0$. Then
\begin{equation}
 q_{1-\alpha}\!\left(L_\Psi(\theta;x^{\rm rob})\right)
 \le R^*(U_\lambda)
 =\eta^*+C_\lambda-\mathcal G_{\rm rob}(U_\lambda).
 \label{eq:quantile-refinement}
\end{equation}
The optimization gain therefore yields a strictly better regret quantile when it exceeds the certificate cost. Appendix~\ref{app:value-calibration} gives the proof and the decomposition of remaining set conservatism.

Expected regret has a direct prediction-bias interpretation. Fix $z$, the predictor, calibration data, and the resulting decisions. When the expectations are finite,
\begin{equation}
 \mathbb{E}\!\left[\Reg(\widehat x;\theta)-\Reg(x^{\rm rob};\theta)\mid z\right]
 =\left\langle\mathbb{E}[\theta\mid z]-\widehat\theta,
 x^{\rm rob}-\widehat x\right\rangle-L_\Psi(\widehat\theta;x^{\rm rob}).
\label{eq:mean-regret-gain}
\end{equation}
Mean regret improves when alignment with the conditional mean prediction error outweighs the nominal opportunity cost. This also identifies PTO as expected-regret optimal when the prediction equals that mean. We provide a two-asset allocation example with strict mean and tail regret improvements over residual-calibrated decisions in Appendix~\ref{app:strict-improvement-examples}.

\subsection{Characterizing and Computing the Robust Decision}
\label{sec:barycenter}

When the nominal decision is not robust-optimal, we solve the minimax-regret problem in Equation~(\ref{eq:robust-center-problem}). The outer minimization is convex, but the uncertainty set may contain infinitely many parameters, and finding a worst-case parameter can require nonconvex optimization. We first identify a finite collection of scenarios that supports a robust optimum, then use this representation to construct a scenario-generation procedure.

Under the assumptions of Theorem~\ref{thm:active-hull}, suppose the robust minimum is attained. Let $\mathcal P(U)$ denote the Borel probability measures on $U$. The following result represents the robust value using distributions supported on active worst-case parameters.

\begin{theorem}[Adversarial barycenter]
\label{thm:jensen-gap-main}
Under the preceding assumptions,
\begin{equation}
    R^*(U)=\max_{\nu\in\mathcal P(U)}
    \left\{
        \mathbb E_\nu[\Psi^*(\theta)]-
        \Psi^*\!\left(\mathbb E_\nu[\theta]\right)
    \right\}.
    \label{eq:jensen-gap-main}
\end{equation}

For a robust optimizer $x^{\rm rob}$, there exists an optimal distribution $\nu^*$ with finite support in $W_U(x^{\rm rob})$. Its barycenter $m^*:=\mathbb E_{\nu^*}[\theta]$ satisfies $m^*\in\partial\Psi(x^{\rm rob})$. Every support point attains the robust regret: $L_\Psi(\theta;x^{\rm rob})=R^*(U)$ for all $\theta\in\operatorname{supp}(\nu^*)$. If $\Psi^*$ is differentiable at $m^*$, then $x^{\rm rob}=x_{m^*}$.
\end{theorem}

\paragraph{Proof sketch.}
Fenchel's inequality bounds the objective in (23) by $R^*(U)$. Theorem~\ref{thm:active-hull} supplies weights on active worst-case parameters whose mean lies in $\partial\Psi(x^{\rm rob})$, attaining equality.
Carath\'eodory's theorem ensures finite support.

Theorem~\ref{thm:jensen-gap-main} expresses the active-scenario balance in Theorem~\ref{thm:active-hull} through an adversarial distribution. The robust decision $x^\mathrm{rob}$ is therefore optimal for the barycenter $m^*$ of a finite set of active worst-case scenarios. The weights describe an adversarial balance between scenarios, rather than their occurrence probabilities.

\paragraph{Scenario generation and optimality certificates.}
We solve a restricted master problem over selected scenarios and use a pricing problem to search for additional worst-case parameters. For a nonempty scenario set $U_J=\{\theta^1,\ldots,\theta^J\}\subseteq U$, solve the convex restricted master
\begin{equation}
    R_J:=
    \min_{x,t}\left\{t:L_\Psi(\theta^j;x)\le t,\;j=1,\ldots,J\right\}.
    \label{eq:restricted-master}
\end{equation}
Let $x_J$ be an optimal solution of (\ref{eq:restricted-master}). The pricing problem evaluates the candidate decision over the full set by computing $\rho_U(x_J)=\sup_{\theta\in U}L_\Psi(\theta;x_J)$.
If the pricing value $\rho_U(x_J)$ exceeds the master value $R_J$ by more than the prescribed tolerance, we add a worst-case parameter to the master and repeat. The following bounds provide a stopping certificate at the desired optimality tolerance.

\begin{proposition}[Scenario-generation certificate]
\label{prop:master-pricing-main}
For every scenario set $U_J\subseteq U$ and an optimal master solution $x_J$,
\begin{equation}
    R_J\le R^*(U)\le \rho_U(x_J).
    \label{eq:master-pricing-bound}
\end{equation}
For $\varepsilon\ge0$, if pricing is solved globally and $\rho_U(x_J)-R_J\le\varepsilon$, then $\rho_U(x_J)-R^*(U)\le\varepsilon$. More generally, any global upper bound on $\rho_U(x_J)$ can replace the exact pricing value in this gap test.
\end{proposition}

For approximate solves, the stopping test based on \eqref{eq:master-pricing-bound} uses a certified master lower bound and a global upper bound on $\rho_U(x_J)$. Heuristic pricing can identify additional scenarios, but feasible adversarial values alone do not certify optimality. These certificates also connect computation to statistical validity: under the assumptions of Corollary~\ref{cor:s4-policy-transfer}, a feasible policy with an optimality gap certified to be at most $\varepsilon$ almost surely inherits the marginal regret guarantee with threshold $\eta_{\alpha,\lambda}+\varepsilon$ (Appendix~\ref{app:basic-certificate}).

\section{Numerical Experiments}
\label{sec:experiments}

We evaluate decision refinement and out-of-sample regret on simplex allocation, constrained portfolio optimization, and real solar-grid data. Baselines include PTO, conformal robust optimization with residual $\ell_2$, box, and ellipsoid scores \citep{johnstone2021conformal,sun2023predict}, and $k$-nearest neighbor robust optimization (KNN RO; \citealt{ohmori2021predictive}). Prediction-based methods share a predictor; KNN RO uses local training outcomes. The comparisons evaluate the complete FY calibration and minimax-regret framework, whereas robust baselines maximize worst-case objective value. Appendix~\ref{app:baseline-scope} discusses the comparison scope. We use $\lambda=2$ and report mean regret, its 95th percentile (Q95), and $\operatorname{CVaR}_{95}$, the average regret in the worst 5\% of cases. Protocols, parameter settings, and detailed results are in Appendix~\ref{app:experimental-details}.

\begin{figure}[htb]
  \centering
  \includegraphics[width=0.7\textwidth]{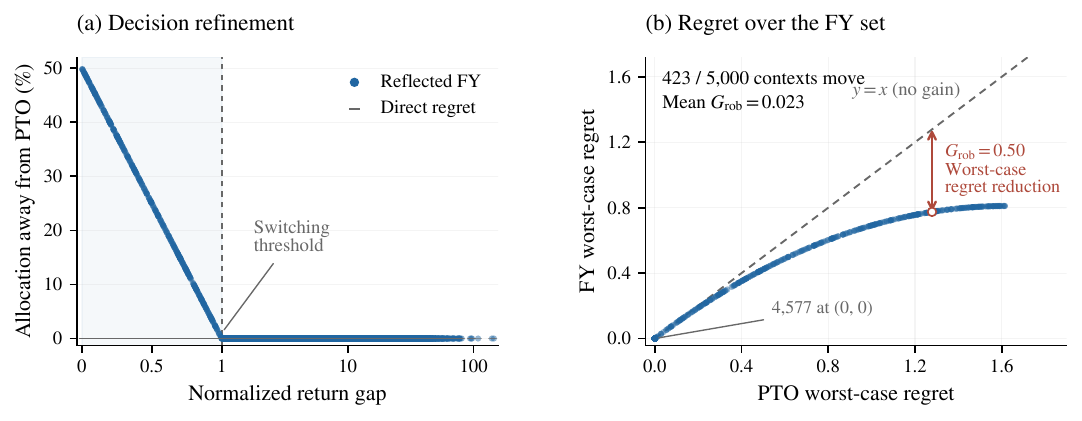}
  \caption{Decision refinement and worst-case regret in the two-asset LP.}
  \label{fig:experimental-refinement}
\end{figure}

\paragraph{A simplex allocation problem.}
We distribute a unit budget over two assets to maximize total return. On 5,000 test contexts with $\alpha=0.05$, Figure~\ref{fig:experimental-refinement}(a) plots allocation transferred away from PTO against the absolute predicted return difference normalized by $\eta_{\alpha,2}/2$; the horizontal scale is linear up to one and logarithmic thereafter. Direct regret calibration retains PTO throughout, whereas FY reallocates weight below the switching threshold of one. Above it, the nominally preferred asset remains optimal over the FY set. Panel~(b) compares worst-case regret before and after optimization over the same FY set, with the vertical arrow measuring $\mathcal G_{\rm rob}(U)$. FY changes 423 decisions, with an average $\mathcal G_{\rm rob}$ of 0.023 overall and 0.272 among those that move. The remaining contexts lie at the origin, where PTO has zero worst-case regret.

To isolate the role of reflection, we separately calibrate the nominal-regret, two-gap, and full FY scores at $\alpha=0.05$ and minimize worst-case regret over each set. In the two-asset QP, full FY changes 998 of 1,000 decisions and releases 838 of 840 binding nominal bounds; the other scores release none. In a controlled prediction-bias example, FY reduces mean regret by 29.40\% and $\operatorname{CVaR}_{95}$ by 18.89\% relative to PTO. Details are in Appendices~\ref{app:simplex-ablation}--\ref{app:score-ablation}.

\paragraph{Constrained portfolio optimization.}
We evaluate refinement under prediction bias in a 20-asset portfolio QP with a quadratic penalty and position limits, using a controlled mean--variance model \citep{markowitz1952portfolio}. Historical training returns are shifted relative to the current calibration and test distribution; Table~\ref{tab:main-qp} reports the shift $\kappa=2$ on 1,000 common test instances at $\alpha=0.1$. FY reduces mean regret by 8.93\% and $\operatorname{CVaR}_{95}$ by 5.51\% relative to PTO, and improves both criteria over all robust baselines. The regret values are multiplied by $10^3$ in the table.

To isolate the value of uncertainty-set design, we apply the same minimax-regret objective to FY and the residual $\ell_2$, box, and ellipsoid sets, holding the predictor, data, feasible set, and calibration level fixed. FY retains lower mean regret and $\operatorname{CVaR}_{95}$ than all three residual methods (Table~\ref{tab:objective-matched-portfolio}), with reductions of approximately 11.4\% and 7.0\% relative to residual $\ell_2$.

\begin{table}[htb]
  \centering
  \begin{minipage}[t]{0.42\textwidth}
    \centering
    \caption{Portfolio QP: original objectives.}
    \label{tab:main-qp}
\small
\setlength{\tabcolsep}{3pt}
\begin{tabular*}{\linewidth}{@{\extracolsep{\fill}}lrrr@{}}
\toprule
Method & Mean & Q95 & CVaR95\\
\midrule
PTO & 3.172 & 6.134 & 7.307\\
FY & \textbf{2.888} & \textbf{5.755} & \textbf{6.904}\\
Residual $\ell_2$ & 5.282 & 9.096 & 10.304\\
Residual box & 3.236 & 6.339 & 7.468\\
Residual ellipsoid & 5.274 & 9.083 & 10.290\\
KNN RO & 5.339 & 9.301 & 10.431\\
\bottomrule
\end{tabular*}

  \end{minipage}\hfill
  \begin{minipage}[t]{0.55\textwidth}
    \centering
    \caption{Portfolio QP: minimax-regret objective.}
    \label{tab:objective-matched-portfolio}
    \small
    \setlength{\tabcolsep}{3pt}
    \begin{tabular*}{\linewidth}{@{\extracolsep{\fill}}lrrrr@{}}
    \toprule
    Method & Mean & Q95 & CVaR95 & Coverage\\
    \midrule
PTO & 3.172 & 6.134 & 7.307 & --\\
FY & \textbf{2.888} & \textbf{5.755} & \textbf{6.904} & 89.30\%\\
Residual $\ell_2$ & 3.259 & 6.277 & 7.420 & 90.50\%\\
Residual box & 4.179 & 7.550 & 8.695 & 90.50\%\\
Residual ellipsoid & 3.263 & 6.289 & 7.423 & 90.50\%\\
KNN RO & 3.374 & 6.507 & 7.605 & 89.90\%\\
    \bottomrule
    \end{tabular*}
  \end{minipage}
\end{table}

Appendix~\ref{app:experiment-qp} further decomposes the gain over PTO, linking it to decision adjustments that compensate for prediction bias. Solver checks there confirm that the performance conclusions persist when the heuristic decisions are replaced by globally certified references.

To examine the tightness of the regret guarantee, Table~\ref{tab:certificate-slack} decomposes certificate slack for the portfolio test instances. The reverse and reflected gaps account for most of the tightening: the mean policy-specific bound is 68.64\% below the score threshold. Further diagnostics in Appendix~\ref{app:certificate-diagnostic} show that the tighter bounds retain empirical regret coverage above the nominal target.

\begin{table}[htb]
\centering
\small
\setlength{\tabcolsep}{4pt}
\caption{Decomposition of portfolio certificate slack. Regret values are multiplied by $10^3$.}
\label{tab:certificate-slack}
\begin{tabular}{lrr}
\toprule
Component & Mean $\times10^3$ & Share\\
\midrule
Unused score budget & $<0.000001$ & $\approx0\%$\\
Weighted reverse gap & 4.136539 & 32.62\%\\
Weighted reflected gap & 8.181811 & 64.52\%\\
Certified optimization gain lower bound & 0.362355 & 2.86\%\\
\bottomrule
\end{tabular}
\end{table}

\paragraph{Real-data solar-grid allocation.}
Finally, we use the publicly released monthly solar-installation records for four Indiana substations from \citet{zhou2026conformalized}. Following their continuous relaxation, we allocate a budget of two upgrades to minimize a smoothed overload penalty. Twelve chronological training/calibration/test windows yield 96 test months, with $\alpha=0.2$. Table~\ref{tab:main-solar} shows that FY reduces $\operatorname{CVaR}_{95}$ by 33.71\% relative to PTO while increasing mean regret by 1.70\%. FY and residual $\ell_2$ attain similar regret, with empirical coverage of 87.50\% and 82.29\%, respectively, against an 80\% target. The substations have equal costs and nearly identical predicted risks relative to calibrated uncertainty, so both methods allocate approximately one half of an upgrade to each station. In the symmetric limit, the two uncertainty sets induce the same allocation despite their different shapes.

\begin{table}[htb]
  \centering
  \caption{Solar-grid regret $\times10^3$ and coverage.}
  \label{tab:main-solar}
  \small
  \setlength{\tabcolsep}{8pt}
  \begin{tabular}{lrrrr}
  \toprule
  Method & Mean & Q95 & CVaR95 & Coverage\\
  \midrule
PTO & \textbf{78.694} & 260.635 & 371.787 & --\\
FY & 80.030 & \textbf{205.938} & \textbf{246.440} & 87.50\%\\
Residual $\ell_2$ & 80.064 & 206.245 & 247.074 & 82.29\%\\
Residual box & 117.741 & 354.090 & 448.768 & 85.42\%\\
Residual ellipsoid & 93.537 & 236.479 & 307.520 & 79.17\%\\
KNN RO & 93.537 & 236.479 & 307.519 & 79.17\%\\
  \bottomrule
  \end{tabular}
\end{table}

\section{Conclusion and Discussion}

We distinguish regret certification of a nominal decision from its refinement through minimax-regret optimization. Exact-regret calibration can provide a tight nominal certificate while leaving the decision uniquely minimax optimal under the stated conditions. We develop reflected Fenchel--Young conformal scores for convex optimization with uncertainty entering linearly in the objective. The reflected score retains additional decision comparisons and gives finite-sample marginal bounds on three decision gaps after conformal calibration, with a regret guarantee for the resulting robust decision. Our analysis characterizes when reoptimization strictly reduces worst-case regret over the calibrated set and connects the active-scenario optimality condition to a finite-support adversarial representation and a master--pricing procedure with optimality certificates when global pricing bounds are available.
The experiments validate our theoretical findings on self-centering and decision refinement and demonstrate gains in decision quality over residual-based robust baselines.

\subsection*{AI Use Statement}
Large language models (LLMs) were used as supporting tools throughout this work. They were primarily used to polish the writing and improve the clarity and presentation of the manuscript. During the early stages of the project, discussions with LLMs also assisted in brainstorming research ideas, and LLM-based tools were used to support code drafting and debugging. For mathematical analysis, LLMs were also used to assist with proof exploration and to check intermediate mathematical derivations. All mathematical claims and proofs were independently verified, revised, and finalized by the authors. The authors remain fully responsible for the scientific content, experimental results, and conclusions of this work.

\subsection*{Ethics Statement}
This work uses synthetic and publicly available data and does not involve human subjects or sensitive personal information. We do not identify specific ethical concerns or direct risks of harm arising from the study.

\subsection*{Reproducibility Statement}
Proofs of the theoretical results under the stated assumptions are provided in Appendix~\ref{app:proofs}. Appendix~\ref{app:experimental-details} documents the data sources and preprocessing, synthetic data generation, data splits, prediction models, baselines, hyperparameters, optimization procedures, and evaluation metrics, together with solver accuracy checks.

\clearpage

\appendix

\section{Proofs and Supplementary Results}
\label{app:proofs}

\paragraph{General setup.}
For deterministic results, fix $z$ and write $\Psi=\Psi_z$, $x_\theta=x_\theta(z)$, and $\widehat\theta=\widehat f(z)$. Interiors and dimensions are relative to the effective space $E=\operatorname{span}(\operatorname{dom}\Psi-\operatorname{dom}\Psi)$. Constraints are included in $\Psi$, and $\partial\Psi$ denotes its full convex subdifferential.
\label{app:effective-spaces}

All maps are measurable, and the optimizer rule is fixed for each $(z,\widehat\theta)$. Set $S_\lambda=+\infty$ outside the admissible domain in \eqref{eq:reflected-score}. Population comparisons condition on $z$; conformal probabilities average over calibration and test pairs, with the predictor, score, and $\lambda$ fixed before calibration.

\subsection{Proofs for Section~\ref{sec:reflected_FY}}
\label{app:self-centering-proof}
\begin{proof}[Proof of Theorem~\ref{thm:self-centering}]
Fenchel equality at an oracle solution gives
\begin{equation}
  L_\Psi(u;x_v)=\Psi^*(u)-\Psi^*(v)-\langle x_v,u-v\rangle.
  \label{eq:fy-oracle-identity}
\end{equation}
Write $f(\theta)=L_\Psi(\theta;\widehat x)$. In case (i), continuity on a neighborhood of the full sublevel implies $f=\eta$ on the boundary of $B_\eta(\widehat\theta)$: a boundary point with $f<\eta$ would have a neighborhood contained in $B_\eta(\widehat\theta)$. Hence $\sup_{\theta\in B_\eta(\widehat\theta)}L_\Psi(\theta;\widehat x)=\eta$.

To prove uniqueness, take any $x\ne\widehat x$, set $d=x-\widehat x$, and choose $\theta_d\in\argmin_{\theta\in B_\eta(\widehat\theta)}\langle\theta,d\rangle$. Since $\widehat\theta$ is interior and $d\ne0$ in effective coordinates, $\theta_d$ lies on the boundary and $\langle\theta_d,d\rangle<\langle\widehat\theta,d\rangle$. Nominal optimality gives $\Psi(x)-\Psi(\widehat x)\ge\langle\widehat\theta,d\rangle$, and therefore
\[
  L_\Psi(\theta_d;x)
  =\eta+\Psi(x)-\Psi(\widehat x)-\langle\theta_d,d\rangle
  >\eta.
\]
Every other decision therefore has strictly larger worst-case regret.

In case (ii), $\Psi^*$ is the support function of $\mathcal X$, so $f$ is finite, nonnegative, and positively homogeneous. Since the effective space has positive dimension, choose $y\in\mathcal X\setminus\{\widehat x\}$. Then $f(y-\widehat x)\ge\|y-\widehat x\|_2^2>0$; scaling this direction shows that $\sup_{\theta\in B_\eta(\widehat\theta)}f(\theta)=\eta$. For any $x\ne\widehat x$, set $d=x-\widehat x$. If $f(-d)>0$, take $t=\eta/f(-d)$; then $-td\in B_\eta(\widehat\theta)$ and
\[
  L_\Psi(-td;x)=f(-td)+t\|d\|_2^2=\eta+t\|d\|_2^2>\eta.
\]
If $f(-d)=0$, then $-td\in B_\eta(\widehat\theta)$ for every $t>0$. The same identity gives $\sup_{\theta\in B_\eta(\widehat\theta)}L_\Psi(\theta;x)=+\infty$. Thus $\widehat x$ is the unique minimizer, including when the nominal linear objective has multiple optimizers.
\end{proof}

\begin{proof}[Proof of Proposition~\ref{prop:certification_tradeoff}]
Let $Y=\Reg(\widehat x;\theta)$ and $M=\sup_{\theta\in U}\Reg(\widehat x;\theta)$. The inclusion $\{\theta\in U\}\subseteq\{Y\le M\}$ implies $\mathbb P(Y\le M)\ge1-\alpha$, hence $M\ge\eta^*$. The regret sublevel at $\eta^*$ has the required coverage by right continuity of the distribution function and attains this bound.

For a nondecreasing transformation $\varphi$, the set $\{r:\varphi(r)\le t\}$ is an initial interval, so its preimage under nominal regret is an open or closed regret sublevel. Theorem~\ref{thm:self-centering} applies to closed sublevels. Write $f(\theta)=L_\Psi(\theta;\widehat x)$. For a positive cutoff $c$, the open sublevel is dense in the closed one: convexity gives $f((1-s)\theta+s\widehat\theta)\le(1-s)c<c$ for $s\in(0,1)$ and $f(\theta)\le c$. Since each scenario loss is continuous, its supremum is the same over either sublevel. The self-centering conclusion therefore also holds for open sublevels.
\end{proof}

\begin{proof}[Proof of Theorem~\ref{thm:three-gap}]
Set $g=\Psi(x_\theta)-\Psi(\widehat x)$ and $d=\widehat x-x_\theta$. Oracle optimality yields
\[
  \Reg(\widehat x;\theta)+\lambda L_\Psi(\widehat\theta;x_\theta)
  =(\lambda-1)g+\langle\lambda\widehat\theta-\theta,d\rangle.
\]
To express this quantity as a scaled FY difference, write $q\{L_\Psi(u;x_\theta)-L_\Psi(u;\widehat x)\} =q\{g+\langle u,d\rangle\}$. Matching the coefficients of $g$ and $d$ uniquely determines $q=\lambda-1$ and $u=r_\lambda$. Rearranging gives \eqref{eq:three-gap}, whose three terms are nonnegative FY gaps. The Bregman representation follows from \eqref{eq:fy-oracle-identity}.
\end{proof}

\begin{proof}[Proof of Corollary~\ref{cor:spo-plus}]
Let $w_c$ be the selected minimizer of $c^\top w$ on $\mathcal X$. For $\Psi=I_{\mathcal X}$,
\[
  S_2(-c,-\widehat c)
  =\max_{w\in\mathcal X}(c-2\widehat c)^\top w
    +2\widehat c^\top w_c-c^\top w_c,
\]
which is the SPO+ loss with the same optimizer selection. The identity uses only attained linear optimization, so convexity of $\mathcal X$ is unnecessary.
\end{proof}

\begin{proof}[Proof of Theorem~\ref{thm:joint-conformal}]
Conditional on the information used to fix the predictor and score, the calibration and test pairs $(z,\theta)$ are exchangeable. Applying the same measurable score rule at each pair's context preserves exchangeability of the $n+1$ scores. Independent continuous tie breakers give the test score a uniform rank in $\{1,\ldots,n+1\}$. If this rank is at most $k=\lceil(n+1)(1-\alpha)\rceil$, the test score does not exceed the calibration threshold, giving coverage probability at least $k/(n+1)$. If $k=n+1$, the threshold is infinite and coverage is automatic. Averaging over the fitting data proves the marginal statement.

To obtain the simultaneous bounds, consider the coverage event with a finite threshold. The test parameter is then admissible, and each nonnegative term in \eqref{eq:three-gap} is bounded by the score, giving all bounds in \eqref{eq:joint-components} on the same event. When the threshold is finite almost surely, this event has probability at least $1-\alpha$.
\end{proof}

\begin{proof}[Proof of the optimizer localization bound]
Strong convexity and $\widehat\theta\in\partial\Psi(\widehat x)$ give $L_\Psi(\widehat\theta;x)\ge\mu\|x-\widehat x\|^2/2$. Combining this with $\lambda L_\Psi(\widehat\theta;x_\theta)\le S_\lambda\le\eta$ proves the stated distance bound. More generally, if $L_\Psi(\widehat\theta;x)\ge\phi(\|x-\widehat x\|)$ for a nondecreasing growth function $\phi$, the same argument gives $\|x_\theta-\widehat x\|\le\phi^\dagger(\eta/\lambda)$, where $\phi^\dagger(t)=\sup\{r\ge0:\phi(r)\le t\}$.
\end{proof}

\subsection{Proofs for Section~\ref{sec:refinement}}
\label{app:basic-certificate}
\label{app:active-hull-proof}
\label{app:value-calibration}
\label{app:jensen-duality}
\begin{proof}[Proof of Proposition~\ref{prop:convex-robust-center}]
For each $\theta$, the loss $L_\Psi(\theta;x)$ is convex in $x$; its supremum is therefore convex. For $\bar\theta=\sum_jp_j\theta^j\in\conv(U)$, convexity of $\Psi^*$ gives
\[
  L_\Psi(\bar\theta;x)
  \le\sum_jp_jL_\Psi(\theta^j;x)\le\rho_U(x).
\]
Taking the supremum over $\bar\theta$ and using $U\subseteq\conv(U)$ proves equality of the worst-case losses and their infima.
\end{proof}

\begin{proof}[Proof of Corollary~\ref{cor:s4-policy-transfer}]
On the conformal coverage event, realized regret is bounded by worst-case regret over the calibrated set. For an exact robust optimizer, \eqref{eq:nominal-upper-bound} bounds this by $\eta_{\alpha,\lambda}$. Theorem~\ref{thm:joint-conformal} gives the stated marginal probability.

Feasible algorithmic policies retain this guarantee if their worst-case regret has a certified global upper bound at most the threshold almost surely. A certified optimality gap at most $\varepsilon$ almost surely instead gives threshold $\eta_{\alpha,\lambda}+\varepsilon$ by~\eqref{eq:nominal-upper-bound}.
\end{proof}

\begin{proof}[Proof of Theorem~\ref{thm:active-hull}]
Write $\rho_U=\Psi+h_U$, where $h_U(x)=\max_{\theta\in U}\{\Psi^*(\theta)-\langle\theta,x\rangle\}$. Compactness of $U$ and continuity of $\Psi^*$ make $h_U$ finite and continuous, with a nonempty compact active set. The maximum rule gives $\partial h_U(x)=-\conv W_U(x)$. The convex sum rule and Fermat's rule then yield
\[
  \partial\rho_U(x)=\partial\Psi(x)-\conv W_U(x),\qquad
  0\in\partial\rho_U(x)
  \iff\partial\Psi(x)\cap\conv W_U(x)\ne\varnothing.
\]
If $\Psi$ is differentiable at $\widehat x$, nominal optimality gives $\partial\Psi(\widehat x)=\{\widehat\theta\}$.
The smooth Legendre case agrees with the Bregman-center conditions of \citet[Theorems~4.3--4.4]{bauschke2010klee}.
\end{proof}

\begin{proof}[Proof of Corollary~\ref{cor:s4-screening-descent}]
The intersection in the optimality condition provides a certificate, and Carath\'eodory's theorem bounds the number of active parameters needed to represent it. To relate this condition to the movement residual, set $K=\partial\rho_U(\widehat x)$. Since $\partial\Psi(\widehat x)$ is nonempty and closed and $\conv W_U(\widehat x)$ is compact, $K$ is closed and $\mathfrak M(\widehat x;U)=\min_{s\in K}\|s\|_*$. This distance is zero exactly when $0\in K$.

Under local finiteness of $\Psi$, $K$ is also compact, and the convex directional derivative equals its support function. Convex minimax gives
\[
  \min_{\|v\|\le1}\rho'_U(\widehat x;v)
  =\min_{\|v\|\le1}\max_{s\in K}\langle s,v\rangle
  =\max_{s\in K}(-\|s\|_*)=-\mathfrak M(\widehat x;U).
\]
\end{proof}

\begin{proof}[Proof of Corollary~\ref{cor:reverse-gap-screening}]
For $\theta\in U$, either $x_\theta=\widehat x$ and nominal regret is zero, or the three-gap identity gives $\Reg(\widehat x;\theta)\le\eta-\lambda\Gamma$. Thus $\rho_U(\widehat x)\le(\eta-\lambda\Gamma)_+$, which is zero when $\eta\le\lambda\Gamma$.
\end{proof}

\begin{proof}[Proof of Proposition~\ref{prop:value-robustification}]
The gain $\mathcal G_{\rm rob}(U)$ is zero exactly when $\widehat x$ minimizes $\rho_U$. By Theorem~\ref{thm:active-hull}, this is equivalent to $\mathfrak M(\widehat x;U)=0$. If $\Psi$ is $\mu$-strongly convex, so is $\rho_U$; its quadratic lower bound implies coercivity and a unique minimizer $x^{\rm rob}$. Applying strong convexity at this minimizer gives
\[
  \mathcal G_{\rm rob}(U)
  \ge\frac\mu2\|\widehat x-x^{\rm rob}\|^2.
\]
For a minimum-norm $s\in\partial\rho_U(\widehat x)$, strong convexity at $\widehat x$, followed by the dual-norm inequality, gives
\[
  \mathcal G_{\rm rob}(U)
  \le\langle s,\widehat x-x^{\rm rob}\rangle
       -\frac\mu2\|\widehat x-x^{\rm rob}\|^2
  \le\max_{t\ge0}\left\{\mathfrak M t-\frac\mu2t^2\right\}
  =\frac{\mathfrak M^2}{2\mu}.
\]
\end{proof}

\begin{proof}[Proof of \eqref{eq:quantile-refinement}]
Fix $z$. If $U$ has coverage at least $1-\alpha$ under $\theta\mid z$, set membership gives $L_\Psi(\theta;x)\le\rho_U(x)$ and hence $q_{1-\alpha}(L_\Psi(\theta;x))\le\rho_U(x)$. For a robust optimizer over $U_\lambda$, the definitions of $C_\lambda$ and $\mathcal G_{\rm rob}$ give
\[
 q_{1-\alpha}(L_\Psi(\theta;x^{\rm rob}))
 \le R^*(U_\lambda)
 =\eta^*+C_\lambda-\mathcal G_{\rm rob}(U_\lambda).
\]
Since $\eta^*$ is the nominal-regret quantile, $\mathcal G_{\rm rob}>C_\lambda$ gives strict quantile improvement. For the population-calibrated FY sublevel in Proposition~\ref{prop:calibration-cost}, $\rho_{U_\lambda}(\widehat x)\le\eta^{\rm FY}_\lambda\le K_\lambda\eta^*$ also yields $C_\lambda\le(K_\lambda-1)\eta^*$.

To separate optimization gain from remaining set conservatism, define $V_\alpha=\inf_x q_{1-\alpha}(L_\Psi(\theta;x))$. The same coverage argument gives $V_\alpha\le R^*(U)$, so
\begin{equation}
 \rho_U(\widehat x)-V_\alpha
 =\mathcal G_{\rm rob}(U)+[R^*(U)-V_\alpha].
 \label{eq:value-conservatism-decomposition}
\end{equation}
The bracket is the remaining set conservatism.
\end{proof}

\begin{proof}[Proof of Theorem~\ref{thm:jensen-gap-main}]
For $\nu\in\mathcal P(U)$, write $m_\nu=\mathbb E_\nu[\theta]$ and $J(\nu)=\mathbb E_\nu[\Psi^*(\theta)]-\Psi^*(m_\nu)$. Expanding the FY loss gives
\begin{equation}
  \rho_U(x)-J(\nu)
  =L_\Psi(m_\nu;x)
   +\mathbb E_\nu[\rho_U(x)-L_\Psi(\theta;x)]\ge0.
  \label{eq:appendix-primal-dual-gap}
\end{equation}
This establishes weak duality. To show attainment, take a robust optimizer $x^{\rm rob}$. Theorem~\ref{thm:active-hull} provides $m^*\in\partial\Psi(x^{\rm rob})\cap\conv W_U(x^{\rm rob})$. Represent $m^*$ as a convex combination of at most $\dim(\operatorname{aff}W_U(x^{\rm rob}))+1$ active parameters, and let $\nu^*$ be the corresponding discrete distribution. Both terms in \eqref{eq:appendix-primal-dual-gap} vanish, giving $J(\nu^*)=R^*(U)$. Each support point has regret $R^*(U)$. Finally, $m^*\in\partial\Psi(x^{\rm rob})$ implies $x^{\rm rob}\in\partial \Psi^*(m^*)$, and differentiability gives $x^{\rm rob}=x_{m^*}$.
Applying the same argument to a finite scenario set gives, when its restricted minimum is attained,
\begin{equation}
  R_J=\max_{p\in\Delta_J}
  \left\{\sum_jp_j\Psi^*(\theta^j)-\Psi^*\!\left(\sum_jp_j\theta^j\right)\right\},
  \qquad\Delta_J=\{p\ge0:\textstyle\sum_jp_j=1\},
  \label{eq:finite-scenario-jensen}
\end{equation}
For Legendre $\Psi$ and scenarios in $\operatorname{int}\operatorname{dom}\Psi^*$, this is the oracle-space Bregman-ball dual of \citet[Eqs.~(6)--(7)]{nock2005fitting}, using $\nabla\Psi(x_{\theta^j})=\theta^j$. Any feasible weights give a lower bound on $R_J$.
\end{proof}

\begin{proof}[Proof of Proposition~\ref{prop:master-pricing-main}]
Restricting scenarios to $U_J\subseteq U$ gives the lower bound $R_J\le R^*(U)$. Feasibility of the master decision $x_J$ for the full problem gives the upper bound $R^*(U)\le\rho_U(x_J)$. Subtracting these bounds proves the stopping rule. The same argument applies to approximate solves:
\begin{equation}
  \underline R_J\le R^*(U)\le\rho_U(x_J)\le\overline P(x_J),
  \label{eq:safe-numerical-sandwich}
\end{equation}
where $\underline R_J$ is a master lower bound and $\overline P(x_J)$ is a global pricing upper bound for that decision.
A feasible adversarial scenario bounds pricing from below and cannot replace $\overline P(x_J)$.
\end{proof}

\subsection{Calibration Properties}
\label{app:coefficient-matching}
\begin{lemma}[Symmetric reflection and quadratic scores]
\label{lem:symmetric-reflection}
For $\lambda>1$, the map $r_\lambda(\theta,\widehat\theta)=\widehat\theta+(\widehat\theta-\theta)/(\lambda-1)$ is a self-inverse reflection about $\widehat\theta$ exactly when $\lambda=2$. If $\Psi^*$ is $C^2$ near $\widehat\theta$, then, for $\delta\to0$,
\[
 S_\lambda(\widehat\theta+\delta,\widehat\theta)
 =\frac{\lambda^2}{2(\lambda-1)}
   \delta^\top\nabla^2\Psi^*(\widehat\theta)\delta+o(\|\delta\|^2),
\]
whose scalar coefficient is uniquely minimized at $\lambda=2$. If $\Psi^*$ is globally quadratic with positive curvature, separate calibration on the same sample yields identical full sublevels for all $\lambda>1$ whenever thresholds are finite, and their robust decision is nominal.
\end{lemma}
\begin{proof}
Applying reflection twice gives $r_\lambda(r_\lambda(\theta,\widehat\theta),\widehat\theta)=\widehat\theta+(\theta-\widehat\theta)/(\lambda-1)^2$. The Taylor expansion follows from the three-gap identity, and differentiating $\lambda^2/(\lambda-1)$ gives its unique minimum at two. For globally quadratic $\Psi^*$,
\[
 S_\lambda(\theta,\widehat\theta)
 =\frac{\lambda^2}{\lambda-1}L_\Psi(\theta;\widehat x).
\]
The positive factor cancels against each calibrated order statistic. The common set is a full nominal-regret sublevel, so Theorem~\ref{thm:self-centering} gives the nominal robust decision for a positive threshold; a zero threshold gives the singleton $\{\widehat\theta\}$.
\end{proof}

Define the two-gap score by
\[
 T_\lambda(\theta,\widehat\theta)
 =L_\Psi(\theta;\widehat x)+\lambda L_\Psi(\widehat\theta;x_\theta).
\]

\begin{proposition}[Two-gap calibration preserves the nominal face]
\label{prop:two-gap-face}
Let $\Psi=\phi+I_{\mathcal X}$, where $\mathcal X$ is a compact polytope and $\phi$ is continuous and convex on $\mathcal X$. Let $F(\widehat x)$ be the smallest face of $\mathcal X$ containing the nominal optimizer. For $\lambda>1$ and finite $\eta\ge0$, form $U_T=\{\theta:T_\lambda(\theta,\widehat\theta)\le\eta\}$ over the full effective parameter space. Then
\[
 \{x\in\mathcal X:\rho_{U_T}(x)<\infty\}\subseteq F(\widehat x).
\]
In particular, if $\widehat x$ is a vertex, it is the unique minimax-regret decision over $U_T$.
For $n\in N_{\mathcal X}(\widehat x)\cap E$ with $\langle n,\widehat x-y\rangle>0$ for some $y\in\mathcal X$, the reflected score satisfies $S_\lambda(\widehat\theta+tn,\widehat\theta)\to\infty$ as $t\to\infty$.
\end{proposition}
\begin{proof}
For $n\in N_{\mathcal X}(\widehat x)\cap E$, set $\theta_t=\widehat\theta+tn$, $t\ge0$. Nominal optimality and the normal-cone inequality make $\widehat x$ optimal along this ray. Any selected optimizer at $t>0$ must also be optimal under $\widehat\theta$, so both gaps vanish and the ray lies in $U_T$. For any $x\in\mathcal X$,
\[
 L_\Psi(\theta_t;x)=L_\Psi(\widehat\theta;x)
       +t\langle n,\widehat x-x\rangle.
\]
If $x\notin F(\widehat x)$, a normal exposing an active face makes the last inner product positive, and worst-case regret is infinite. The nominal policy has worst-case regret at most $\eta$, proving the vertex conclusion.
Along the same ray,
\[
 S_\lambda(\widehat\theta+tn,\widehat\theta)
 =\max_{y\in\mathcal X}\{t\langle n,\widehat x-y\rangle
      -(\lambda-1)L_\Psi(\widehat\theta;y)\}.
\]
Evaluating at a feasible $y$ with positive coefficient of $t$ proves divergence and truncation by any finite FY threshold.
\end{proof}

\begin{proposition}[Comparison with exact-regret calibration]
\label{prop:calibration-cost}
Suppose $\Psi^*\in C^2(\mathbb R^d)$ and $mI\preceq\nabla^2\Psi^*(u)\preceq LI$ for all $u$, with $0<m\le L$. Write $K_\lambda=1+(L/m)\{\lambda^2/(\lambda-1)-1\}$. Then
\begin{equation}
  \Reg(\widehat x;\theta)
  \le S_\lambda(\theta,\widehat\theta)
  \le K_\lambda\Reg(\widehat x;\theta).
  \label{eq:score-cost-comparison}
\end{equation}
At a fixed context, the population threshold $\eta^{\rm FY}_\lambda=q_{1-\alpha}(S_\lambda(\theta,\widehat\theta))$ therefore satisfies
\begin{equation}
  \eta^*\le\eta^{\rm FY}_\lambda\le K_\lambda\eta^*.
  \label{eq:threshold-cost-comparison}
\end{equation}
The same comparison holds for paired calibration order statistics whenever the curvature bounds hold uniformly across contexts.
\end{proposition}

\begin{proof}
The Hessian bounds give $m\|u-v\|_2^2/2\le L_\Psi(u;x_v)\le L\|u-v\|_2^2/2$. Hence
\[
  L_\Psi(\widehat\theta;x_\theta)
  \le\frac{L}{m}L_\Psi(\theta;\widehat x),\qquad
  L_\Psi(r_\lambda;\widehat x)
  \le\frac{L}{m(\lambda-1)^2}L_\Psi(\theta;\widehat x).
\]
Substitution into the three-gap identity gives the upper bound, since $\lambda+1/(\lambda-1)=\lambda^2/(\lambda-1)-1$. The lower bound is immediate from that identity. Monotonicity of quantiles and order statistics proves the threshold comparison.
\end{proof}

\subsection{Set Geometry and Local Movement}
\label{app:lp-fy-sets}
\begin{lemma}[Polyhedral representation and compactness]
\label{lem:polyhedral-fy-sets}
Let $\Psi=I_{\mathcal X}$ for a bounded polytope $\mathcal X=\conv V$. Among true-optimal vertices, select one maximizing $\widehat\theta^\top v$, resolving remaining ties by a fixed vertex order. For a closed polyhedral parameter domain $\Theta$, $\lambda>1$, and finite $\eta\ge0$,
\begin{equation}
 \mathcal U_{\lambda,\eta}(\widehat\theta)=\bigcup_{v\in V}
 \left\{\theta\in\Theta:
 (u-v)^\top\theta\le0,\quad
 (u-v)^\top(\lambda \widehat\theta-\theta)\le\eta\quad\forall u\in V\right\}.
 \label{eq:lp-fy-cells}
\end{equation}
Its projection onto the effective space $E=\operatorname{span}(\mathcal X-\mathcal X)$ is compact.
\end{lemma}
\begin{proof}
For a true-optimal vertex $v$, positive homogeneity gives
\[
 S_{\lambda,v}(\theta,\widehat\theta)
 =\Psi^*(\lambda \widehat\theta-\theta)-(\lambda \widehat\theta-\theta)^\top v
 =\Psi^*(\theta)+\Psi^*(\lambda \widehat\theta-\theta)-\lambda \widehat\theta^\top v.
\]
The prediction-preferred rule minimizes this score among true optimizers. Each branch in \eqref{eq:lp-fy-cells} therefore implies that the selected score is at most $\eta$; conversely, any parameter in the FY set belongs to its selected vertex's branch. This proves the finite union representation and closedness.

With $w_{\mathcal X}(a)=\Psi^*(a)+\Psi^*(-a)$, subadditivity and $\widehat\theta^\top v\le\Psi^*(\widehat\theta)$ give
\[
 S_\lambda(\theta,\widehat\theta)\ge w_{\mathcal X}(\theta)-\lambda w_{\mathcal X}(\widehat\theta).
\]
The width is positive on every nonzero direction of $E$, so compactness of its unit sphere gives $w_{\mathcal X}(a)\ge c_{\mathcal X}\|a\|_2$ on $E$ for some $c_{\mathcal X}>0$. Width is invariant along $E^\perp$, so the bound also controls the projection of every feasible parameter. Projected branches are closed polyhedra, and their finite union is bounded.
\end{proof}

\begin{proposition}[Local curvature and decision movement]
\label{prop:local-movement-law}
In one dimension, suppose $\Psi^*$ is $C^3$ near $\widehat\theta$, with $h=(\Psi^*)''(\widehat\theta)>0$ and $\tau=(\Psi^*)'''(\widehat\theta)$. For fixed $\lambda>1$, assume the complete sublevel $U_\eta=\{\theta:S_\lambda(\theta,\widehat\theta)\le\eta\}$ is a compact interval shrinking to $\widehat\theta$ as $\eta\downarrow0$. Its unique robust center satisfies
\begin{equation}
  x^{\rm rob}-\widehat x
  =\frac{2-\lambda}{3\lambda^2}\frac{\tau}{h}\eta+o(\eta).
  \label{eq:local-movement-law}
\end{equation}
\end{proposition}

\begin{proof}
Translate $\widehat\theta$ to zero and write $U_\eta=[t_-,t_+]$. Since the loss is convex in the parameter, its maximum occurs at an endpoint. We therefore consider the decision that equalizes the two endpoint losses:
\[
  x_0=\frac{\Psi^*(t_+)-\Psi^*(t_-)}{t_+-t_-}.
\]
The mean value theorem gives $m\in(t_-,t_+)$ with $(\Psi^*)'(m)=x_0$. Thus $m\in\partial\Psi(x_0)\cap\conv\{t_-,t_+\}$, so the active-hull condition establishes optimality. The subgradient bound is strict when using $t_+$ for $x<x_0$ and $t_-$ for $x>x_0$, proving uniqueness and $x^{\rm rob}=x_0$.

Expanding $S_\lambda(t,0)$ gives
\[
  S_\lambda(t,0)=a_2t^2+a_3t^3+o(t^3),\qquad
  a_2=\frac{\lambda^2h}{2(\lambda-1)},\quad
  a_3=\frac{\lambda^2(2\lambda-3)\tau}{6(\lambda-1)^2}.
\]
With $r=\sqrt{\eta/a_2}$, the two boundary roots satisfy $t_\pm=\pm r-a_3r^2/(2a_2)+o(r^2)$. Substituting into the secant slope yields
\[
  x^{\rm rob}-(\Psi^*)'(0)
  =\left(\frac\tau6-\frac{ha_3}{2a_2}\right)r^2+o(r^2),
\]
which simplifies to \eqref{eq:local-movement-law}.
\end{proof}

\begin{proposition}[Better calibration without decision movement]
\label{prop:anisotropic-calibration}
Let $\Psi(x)=x^\top H^{-1}x/2$ on $\mathbb R^d$, $\widehat\theta=0$, and $\theta\sim\mathcal N(0,\sigma^2I_d)$, with $d\ge2$ and $\sigma>0$. Let $B_2$ be the smallest Euclidean ball centered at zero with coverage $1-\alpha$, and let $U_\lambda$ be the population-calibrated FY set. For $H=\operatorname{diag}(1,\varepsilon,\ldots,\varepsilon)$, $0<\varepsilon\le1$, both sets have robust center $\widehat x=0$, but
\begin{equation}
  \lim_{\varepsilon\downarrow0}
  \frac{R^*(B_2)}{R^*(U_\lambda)}
  =\frac{\chi^2_{d,1-\alpha}}{\chi^2_{1,1-\alpha}},
  \label{eq:anisotropic-certificate-ratio}
\end{equation}
where $\chi^2_{k,p}$ denotes the $p$-quantile of a chi-squared distribution with $k$ degrees of freedom. For fixed $\alpha\in(0,1)$, this limiting ratio grows linearly with dimension.
\end{proposition}

\begin{proof}
Here $\Psi^*(\theta)=\theta^\top H\theta/2$ and $S_\lambda(\theta,0)=\lambda^2\Psi^*(\theta)/(\lambda-1)$. Thus $U_\lambda=\{\theta:\Psi^*(\theta)\le\eta^*\}$ and $R^*(U_\lambda)=\eta^*$. Symmetry of either set and strict convexity of $\Psi$ make zero its unique robust center. The squared radius of $B_2$ is $\sigma^2\chi^2_{d,1-\alpha}$, so
\[
  R^*(B_2)=\frac{\sigma^2}{2}\chi^2_{d,1-\alpha},\qquad
  \eta^*=\frac{\sigma^2}{2}\,
  q_{1-\alpha}\!\left(Z_1^2+\varepsilon\sum_{j=2}^d Z_j^2\right),
\]
where the $Z_j$ are independent standard normals. For each fixed $d$, the latter quantile converges to $\chi^2_{1,1-\alpha}$ as $\varepsilon\downarrow0$. Finally, $\chi^2_{d,1-\alpha}/d\to1$ as $d\to\infty$.
\end{proof}

\subsection{Examples of Decision Refinement}
\label{app:strict-improvement-examples}
For the first two examples, let $x=(p,1-p)$, $p\in[0,1]$, with predicted return difference $h>0$ and realized difference $D$. Regret is $R_p(d)=p(-d)_++(1-p)d_+$. We use $\lambda=2$ and minimize worst-case regret over each calibrated full set.
\begin{example}[Strict improvement under systematic ranking bias]
\label{prop:ranking-bias-improvement}
Suppose $D<0$ almost surely, its CDF is continuous, and $\mathbb E|D|<\infty$. For population calibration at coverage $1-\alpha$, let $q=q_{1-\alpha}(-D)>0$. Direct-regret and FY calibration have the same coverage event and nominal regret certificate, with
\[
 U_{\rm DR}=[-q,\infty),\quad p_{\rm DR}=1,
 \qquad U_{\rm FY}=[-q,4h+q],\quad
 p_{\rm FY}=\frac{4h+q}{4h+2q}.
\]
For every true outcome, $R_{p_{\rm FY}}(D)=p_{\rm FY}R_1(D)<R_1(D)$. Thus mean regret and $\operatorname{CVaR}_\beta$ strictly decrease for every $\beta\in[0,1)$.
One such model is $D=h-b+\epsilon$, with centered continuous noise $|\epsilon|\le a$ and $b>h+a$, representing a shift that reverses the predicted ranking.
\end{example}
\begin{proof}
On $D<0$, the direct score is $-D$ and the FY score is $2h-D$, giving thresholds $q$ and $2h+q$. Their full sublevels are the stated sets, and both membership events are $D\ge-q$. Every $p<1$ has unbounded regret on $U_{\rm DR}$. Over $U_{\rm FY}$ the objective is $\max\{pq,(1-p)(4h+q)\}$; balancing the endpoints yields $p_{\rm FY}\in(1/2,1)$. True regret is $p(-D)$, so expectation and positive homogeneity of CVaR prove the result.
\end{proof}

\begin{example}[Strict improvement over residual calibration at the same coverage]
\label{prop:residual-comparison}
Suppose $D>2h$ almost surely, with a continuous distribution and finite mean. Use canonical return vectors $\widehat\theta=(h/2,-h/2)$ and $\theta=(D/2,-D/2)$. On the same $n$ iid calibration observations, separately calibrate FY and the Euclidean residual score at rank $k=\lceil(n+1)(1-\alpha)\rceil\le n$. Write $q=D_{(k)}$. The two policies have the same test membership event $D_{\rm test}\le q$, and
\[
 p_{\rm FY}=\frac{q}{q+(q-4h)_+}
 >\frac{q}{2(q-h)}=p_{\ell_2}.
\]
Conditional on the calibration sample, FY has strictly lower mean regret and $\operatorname{CVaR}_\beta$ for all $\beta\in[0,1)$.
\end{example}
\begin{proof}
On the true support the FY score is $D-2h$ and the residual norm is $(D-h)/\sqrt2$. Their calibrated full sets project onto the effective return-difference coordinate as
\[
 U_{\rm FY}=[\min\{0,4h-q\},q],\qquad U_{\ell_2}=[2h-q,q].
\]
The common-return direction cancels from regret. Balancing the losses at the endpoints gives the stated allocations; $q>2h$ makes the inequality strict. Every true outcome has regret $(1-p)D$, so both mean and CVaR are strictly lower for FY. The identical membership event has marginal probability $k/(n+1)$ by continuity and iid sampling.
\end{proof}

\begin{example}[Nonquadratic scores without decision movement]
\label{ex:nonquadratic-no-movement}
Let $\widehat\theta=0$, $\lambda=2$, and $\Psi^*(\theta)=\|\theta\|_2^2/2+\theta_1^4/4$. Then $S_2(\theta,0)=2(\|\theta\|_2^2+\theta_1^4)$, yet the nominal decision remains robust-optimal over every finite score sublevel.
\end{example}
\begin{proof}
The sublevel is compact and symmetric, and nominal regret $\Psi^*(\theta)$ is symmetric. Hence $0\in\conv W_U(0)\cap\partial\Psi(0)$, and Theorem~\ref{thm:active-hull} establishes optimality.
\end{proof}

\section{Experimental Details}
\label{app:experimental-details}

We first describe the common protocol and baselines, then present the data, solution methods, and additional results for the experiments in Section~\ref{sec:experiments}.

\subsection{Common Protocol and Baselines}
\label{app:experiment-protocol}
\label{app:experiment-baselines}

\paragraph{Data splits and calibration.}
To compare methods on common data, we generate 4,000 training, 1,000 tuning, and 2,000 calibration observations for the synthetic simplex and portfolio experiments, using master seed 20260903 and independent split streams. Their test sets contain 5,000 and 1,000 contexts, respectively. Solar-grid data use the chronological splits in Appendix~\ref{app:experiment-solar}.

Predictors and residual geometry are fitted before calibration, and all methods share the realized parameters, constraints, and hindsight optimum. Each method calibrates its own score using \eqref{eq:cp}. With 2,000 calibration observations, the selected ranks are 1,801 at $\alpha=0.1$ and 1,901 at $\alpha=0.05$.

The two-asset score ablations use $\alpha=0.05$ and $\lambda=2$, with the predictor, observations, and constraints fixed. The objective-matched portfolio comparison, gain decomposition, and certificate diagnostics use $(\alpha,\kappa)=(0.1,2)$ and the globally certified FY reference policies from Appendix~\ref{app:solver-accuracy}.

\paragraph{Baseline construction.}
PTO maximizes $\langle\widehat\theta,x\rangle-\Psi(x)$, FY minimizes worst-case regret over its reflected-score set, and the residual baselines maximize $\min_{\theta\in U}\{\langle\theta,x\rangle-\Psi(x)\}$ using the same predictor. Their scores are
\[
  s_2=\|\theta-\widehat\theta\|_2,\qquad
  s_{\rm box}=\max_j\frac{|\theta_j-\widehat\theta_j|}{\widehat s_j(z)},
  \qquad
  s_{\rm ell}=\|\widehat\Sigma^{-1/2}(\theta-\widehat\theta)\|_2.
\]
Each box scale estimates the 0.8 quantile of absolute training residuals using 40 depth-two boosting trees, with a floor of $10^{-6}$. The matrix $\widehat\Sigma$ is the Ledoit--Wolf covariance of training residuals. KNN RO uses the mean and Ledoit--Wolf covariance of the outcomes at the 100 nearest training contexts in standardized context space, or all available observations if fewer than 100. In the controlled QP, all these quantities are fitted on historical training data.

For an ellipsoid $U=\{m+e:e^\top\Sigma^{-1}e\le q^2\}$, the support function gives the convex counterpart
\begin{equation}
  \max_{x\in\mathcal X}
  \left\{m^\top x-\phi(x)-q\sqrt{x^\top\Sigma x}\right\},
  \label{eq:ellipsoid-counterpart}
\end{equation}
where $\phi=0$ for the linear programs and $\phi(x)=\tfrac12x^\top Hx$ for the QP. The residual $\ell_2$ case uses $m=\widehat\theta$ and $\Sigma=I$; the box replaces the norm penalty by $q\sum_j\widehat s_j(z)|x_j|$.

\paragraph{Discussion of other decision-aware methods.}
\label{app:baseline-scope}
Our experiments examine calibration and robust refinement of fixed point predictions. Conformal Risk Control \citep{angelopoulos2024conformal} controls expected bounded monotone losses for a prescribed output family. Applying it to decision regret would require a suitable bounded, monotone loss family; the realized regret of a reoptimized decision need not be monotone in set size.

Utility-Directed Conformal Prediction \citep{cortes-gomez2025utility} combines class probabilities with set costs to construct low-cost prediction sets. Risk-Averse Calibration \citep{kiyani2025decision} uses label probabilities to construct utility-superlevel sets and max--min actions targeting a utility quantile. Both post-process fixed predictors, but adapting their finite-label algorithms here would require an outcome-probability model and a continuous-domain implementation or discretization.

The end-to-end approaches of \citet{chenreddy2024end} and \citet{yeh2025endtoend} learn uncertainty representations through downstream optimization losses, with the latter also differentiating through conformal calibration. They apply to continuous optimization, including portfolio allocation. Their evaluation would require separate training and tuning, comparing the combined effects of learning and calibration rather than refinement of a fixed predictor.

\citet{wang2026optimal} propose Risk-Optimal Conformal Prediction using probabilistic predictions and a worst-case expected-loss criterion that includes outcomes outside the prediction set. Our criterion minimizes worst-case regret within the set. Because worst-case out-of-set regret can be infinite on our unbounded synthetic parameter domains, applying their criterion would also require an outcome-domain or loss restriction.

\paragraph{Evaluation.}
We evaluate regret as $L_\Psi(\theta;x)$ using the same realized $\theta$ for every method. A reduction in mean regret therefore equals an increase of the same size in mean realized objective value. Q95 uses linear interpolation, and $\operatorname{CVaR}_{95}$ averages the largest 5\% of empirical regret mass. Movement is measured by $\|x-\widehat x\|_2$, and a decision is counted as changed when its infinity-norm difference from PTO exceeds $10^{-6}$. Empirical coverage is evaluated using each method's own parameter or score event.

The synthetic comparisons use a single training seed. We construct pointwise 95\% intervals from 2,000 paired bootstrap resamples of the common test observations, conditional on the fitted predictor and calibration sample.

\subsection{Contextual Simplex Allocation}
\label{app:experiment-simplex}

\paragraph{Data and prediction.}
To study refinement in an LP, we allocate a unit budget as $x=(p,1-p)$, $p\in[0,1]$, to maximize $\theta^\top x$. Contexts satisfy $z\sim N((1,1)^\top,2.25I_2)$, and returns are
\[
  \theta_1=-5z_1-2z_2^2-\epsilon_1,\qquad
  \theta_2=-3z_1^2-z_2-\epsilon_2,\qquad
  \epsilon\sim N(0,I_2).
\]
We fit a ridge predictor with quadratic features and regularization parameter 10, selected by five-fold training cross-validation using the one-standard-error rule. Figure~\ref{fig:experimental-refinement} and the score ablation use $\alpha=0.05$; Table~\ref{tab:simplex-sensitivity} varies coverage and reflection strength.

\paragraph{Exact refinement.}
\label{app:experiment-mechanism}
To identify when FY departs from PTO, we solve the robust problem in the return-difference coordinate $d=\theta_1-\theta_2$. Relabel the nominally preferred asset as asset 1, so that $h=|\widehat\theta_1-\widehat\theta_2|>0$, and let $p$ be its allocation. At $\lambda=2$, when $2h<\eta$, the FY set projects to $[2h-\eta,2h+\eta]$. Hence
\[
  \rho_U(p)=\max\{p(\eta-2h),(1-p)(\eta+2h)\},
  \qquad
  p_{\rm FY}=\frac12+\frac{h}{\eta}.
\]
When $2h\ge\eta$, the set lies within the nominal decision region and $p_{\rm FY}=1$. Thus the normalized return gap in Figure~\ref{fig:experimental-refinement} is $2h/\eta$, and the allocation transferred away from PTO is $\frac12(1-2h/\eta)_+$.

For comparison, direct nominal-regret calibration with threshold $q>0$ gives the projected set $[-q,\infty)$. Any $p<1$ then has infinite worst-case regret, whereas PTO has value $q$. PTO also remains minimax optimal at $q=0$. These explicit solutions give the two curves in panel (a).

Evaluating these solutions on the test contexts gives Figure~\ref{fig:experimental-refinement}: FY adjusts only when the predicted return gap is small relative to the calibrated threshold, and panel (b) measures the resulting reduction in worst-case regret over the same FY set.

\paragraph{Score ablation.}
\label{app:simplex-ablation}
To isolate the reflected term, we separately calibrate $L_\Psi(\theta;\widehat x)$, $T_\lambda$ from Proposition~\ref{prop:two-gap-face}, and $S_\lambda$ on the same 2,000 observations and solve each minimax-regret problem exactly. Table~\ref{tab:simplex-score-ablation} shows that the first two scores retain PTO despite positive thresholds at $\alpha=0.05$. The two-gap set retains an unbounded effective ray; adding reflection permits decision movement.

\begin{table}[htbp]
\centering
\small
\setlength{\tabcolsep}{4pt}
\caption{Two-asset LP score ablation at $\alpha=0.05$ on 5,000 test contexts. Mean and CVaR$_{95}$ are multiplied by $10^3$; thresholds are unscaled. Moved counts decisions differing from PTO.}
\label{tab:simplex-score-ablation}
\begin{tabular}{lrrrrr}
\toprule
Score & Threshold & Mean & CVaR$_{95}$ & Coverage & Moved\\
\midrule
PTO & -- & 50.183 & 994.538 & -- & 0\\
Nominal regret & 0.1940 & 50.183 & 994.538 & 95.20\% & 0\\
Two-gap & 1.2827 & 50.183 & 994.538 & 95.10\% & 0\\
Reflected FY & 1.6208 & 56.820 & 933.392 & 94.50\% & 423\\
\bottomrule
\end{tabular}
\end{table}

Relative to PTO and two-gap, FY trades higher mean regret for a lower CVaR$_{95}$ point estimate, whose paired 95\% difference interval crosses zero. The mean-regret increase also holds under the known conditional distribution. Thus enabling refinement can entail a mean--tail tradeoff.

\paragraph{Additional results and sensitivity.}
\label{app:experiment-results}
To compare the complete pipelines, we evaluate all baselines at $\alpha=0.1$ (Table~\ref{tab:additional-main-results}). FY has the smallest mean and CVaR$_{95}$ point estimates in this setting. The residual ellipsoid and $\ell_2$ policies coincide because covariance shrinkage gives a scalar multiple of the identity. The regret-robust ellipsoid uses this same set with the minimax-regret objective; the global ellipsoid is fitted to all training outcomes.

We study sensitivity to coverage and reflection by varying $\alpha$ or $\lambda$ while holding the predictor and observations fixed and recalibrating each score (Table~\ref{tab:simplex-sensitivity}). Higher target coverage or smaller $\lambda$ can increase movement, whereas a zero threshold caused by score mass at zero retains PTO. Greater movement does not consistently improve both mean and tail regret.

\begin{table}[htbp]
  \centering
  \caption{Contextual simplex results at $\alpha=0.1$. Movement is mean Euclidean distance from PTO; coverage uses each method's own set.}
  \label{tab:additional-main-results}
  \small
  \setlength{\tabcolsep}{4pt}
  \begin{tabular}{lrrrrr}
    \toprule
Method & Mean & Q95 & CVaR95 & Movement & Coverage\\
    \midrule
PTO & 0.0502 & 0.1234 & 0.9945 & 0.0000 & --\\
FY & 0.0499 & 0.2174 & 0.9621 & 0.0077 & 89.8\%\\
Residual $\ell_2$ & 0.1149 & 0.7273 & 1.0428 & 0.1009 & 91.7\%\\
Residual box & 0.0502 & 0.1514 & 0.9930 & 0.0045 & 90.9\%\\
Residual ellipsoid & 0.1149 & 0.7273 & 1.0428 & 0.1009 & 91.7\%\\
KNN RO & 0.2410 & 1.3794 & 2.7948 & 0.1244 & 89.7\%\\
Residual ellipsoid (regret) & 0.1539 & 0.7888 & 1.0700 & 0.1259 & 91.7\%\\
Global ellipsoid & 4.2643 & 13.5813 & 18.6646 & 0.7331 & 89.8\%\\
    \bottomrule
  \end{tabular}
\end{table}

\begin{table}[htbp]
  \centering
  \caption{Simplex FY sensitivity. The $\alpha$ grid fixes $\lambda=2$, and the $\lambda$ grid fixes $\alpha=0.1$. Each configuration uses its own calibrated threshold.}
  \label{tab:simplex-sensitivity}
\small
\setlength{\tabcolsep}{4.5pt}
\begin{tabular}{rrrrrrrr}
\toprule
$\alpha$ & $\lambda$ & $\eta$ & Coverage & Mean & CVaR95 & Moved & Mean $\mathcal G_{\rm rob}$\\
\midrule
0.05 & 2 & 1.6208 & 94.50\% & 0.0568 & 0.9334 & 8.46\% & 0.0230\\
0.10 & 2 & 0.3912 & 89.82\% & 0.0499 & 0.9621 & 2.06\% & 0.0014\\
0.20 & 2 & 0.0000 & 87.56\% & 0.0502 & 0.9945 & 0.00\% & 0.0000\\
0.30 & 2 & 0.0000 & 87.56\% & 0.0502 & 0.9945 & 0.00\% & 0.0000\\
0.40 & 2 & 0.0000 & 87.56\% & 0.0502 & 0.9945 & 0.00\% & 0.0000\\
0.10 & 1.25 & 1.2419 & 89.70\% & 0.0602 & 0.9355 & 10.36\% & 0.0215\\
0.10 & 1.5 & 0.8732 & 89.62\% & 0.0530 & 0.9398 & 5.98\% & 0.0090\\
0.10 & 3 & 0.0000 & 91.04\% & 0.0502 & 0.9945 & 0.00\% & 0.0000\\
0.10 & 5 & 0.0000 & 92.70\% & 0.0502 & 0.9945 & 0.00\% & 0.0000\\
\bottomrule
\end{tabular}

\end{table}

\subsection{Constrained Portfolio Optimization}
\label{app:experiment-qp}

\paragraph{Data and prediction.}
To examine refinement under prediction bias with curvature and position limits, we maximize $\theta^\top x-\tfrac12x^\top Hx$ with $m=20$, $H=I_{20}$, and cap $u=0.2$ over
\[
  \mathcal X=\{x\in\mathbb R^{20}:\mathbf1^\top x=1,\ 0\le x_j\le0.2\}.
\]
Calibration and test observations follow $\theta=c+Bz+\sigma\xi$, where $z\sim N(0,I_5)$, $\xi\sim N(0,I_{20})$, and $\sigma=0.03$. The intercept is
\[
  c=(0.35,0.35,0.18,0.16,0.14,0.12,-0.02,-0.30,\ldots,-0.30)^\top.
\]
The columns of $B$ are $0.003$ times
\[
  \frac{e_3-e_4}{\sqrt2},\
  \frac{e_4-e_5}{\sqrt2},\
  \frac{e_5-e_6}{\sqrt2},\
  \frac{e_3+e_4+e_5+e_6-4e_7}{\sqrt{20}},\
  \frac{e_1-e_2}{\sqrt2}.
\]
Historical training and tuning returns include the additional shift $\kappa\sigma v$, with $v=(e_7-e_3)/\sqrt2$ and $\kappa\in\{0,0.5,1,2,4\}$. Calibration and test observations follow the current distribution, so the shift affects predictions through the historical training data. We select the predictor by historical tuning MSE from ridge models with penalties $\{1,10,100,1000\}$ and a neural network with two hidden layers. Ridge with penalty 1000 is selected in every shift regime; the main table uses $\kappa=2$.

\paragraph{Master and pricing formulations.}
\label{app:qp-reformulation}
For general $H\succ0$, write $\phi(x)=\tfrac12x^\top Hx$ and use the capped simplex $\mathcal X=\{x:\mathbf1^\top x=1,\ 0\le x\le u\mathbf1\}$. The oracle and regret are
\[
  \Psi^*(\theta)=\max_{y\in\mathcal X}\{\theta^\top y-\phi(y)\},
  \qquad L_\Psi(\theta;x)=\Psi^*(\theta)+\phi(x)-\theta^\top x.
\]
For any scalar $t$, $\Psi^*(\theta+t\mathbf1)=\Psi^*(\theta)+t$, so common-return shifts leave both regret and the FY score unchanged. We center $\widehat\theta$ and work on $E=\{\theta:\mathbf1^\top\theta=0\}$ for FY pricing.

For scenarios $\theta^1,\ldots,\theta^J$ satisfying the FY score constraint, separating the common quadratic term gives the master QP
\begin{equation}
  R_J=\min_{x\in\mathcal X,\ t\in\mathbb R}
  \left\{\tfrac12x^\top Hx+t:
    t+(\theta^j)^\top x\ge \Psi^*(\theta^j),\ j=1,\ldots,J\right\}.
  \label{eq:qp-master}
\end{equation}
The scenario values are cached, and each new scenario adds a linear constraint. The master multipliers supply the weights in \eqref{eq:finite-scenario-jensen}.

Let $y=x_\theta$. With bound multipliers $a,b\ge0$ and budget multiplier $\gamma\in\mathbb R$, the oracle KKT conditions are
\begin{equation}
  y\in\mathcal X,\qquad
  \theta=Hy-a+b+\gamma\mathbf1,\qquad
  a_jy_j=b_j(u-y_j)=0.
  \label{eq:qp-true-kkt}
\end{equation}
Multiplying stationarity by $y$ gives $\Psi^*(\theta)=\tfrac12y^\top Hy+u\mathbf1^\top b+\gamma$. For the reflected oracle at $r=r_\lambda$, introduce dual variables $\widetilde a,\widetilde b\ge0$, $\widetilde\gamma\in\mathbb R$, and a free vector $v$, with
\[
  Hv=r+\widetilde a-\widetilde b-\widetilde\gamma\mathbf1,
  \qquad
  D_r=\tfrac12v^\top Hv+u\mathbf1^\top\widetilde b+\widetilde\gamma.
\]
QP duality gives $\Psi^*(r)=\min D_r$ over these variables. Substituting the true-oracle identity into the score yields the equivalent pricing model
\begin{equation}
\begin{aligned}
  \max\quad &\tfrac12y^\top Hy+u\mathbf1^\top b+\gamma
               +\phi(x)-\theta^\top x\\
  \text{s.t.}\quad
    &\eqref{eq:qp-true-kkt},\quad \theta\in E,\quad
      r=(\lambda\widehat\theta-\theta)/(\lambda-1),\\
    &Hv=r+\widetilde a-\widetilde b-\widetilde\gamma\mathbf1,
      \quad a,b,\widetilde a,\widetilde b\ge0,\\
    &(\lambda-1)D_r+\tfrac{\lambda+1}{2}y^\top Hy
      -\lambda\widehat\theta^\top y+u\mathbf1^\top b+\gamma\le\eta.
\end{aligned}
\label{eq:qp-full-pricing}
\end{equation}
Every feasible point of \eqref{eq:qp-full-pricing} satisfies $D_r\ge \Psi^*(r)$ and hence the original score constraint. Conversely, for every parameter satisfying that constraint, an optimal reflected dual solution gives a feasible point of the reformulation. We use this nonconvex formulation to obtain global pricing bounds for the certification study below, and the following boundary search to compute the reported policies.

\paragraph{Boundary search.}
\label{app:experiment-numerics}
On an oracle region $C_I$, the KKT system gives $x_\theta=F_I\theta+f_I$ and $\Psi^*(\theta)=\tfrac12\theta^\top F_I\theta+f_I^\top\theta+c_I$, with $F_I\succeq0$. For a true/reflected region pair $(I,K)$, write $y=x_\theta$ and $y_r=x_{r_\lambda}$. Differentiation gives
\begin{equation}
\begin{aligned}
  g&:=\nabla_\theta L_\Psi(\theta;x)=y-x,\\
  s&:=\nabla_\theta S_\lambda
      =y-y_r+\lambda F_I(\theta-\widehat\theta),\\
  Q_{IK}&:=\nabla^2_\theta S_\lambda
      =(\lambda+1)F_I+F_K/(\lambda-1).
\end{aligned}
\label{eq:qp-search-geometry}
\end{equation}
These derivatives guide the search within each region pair. When a proposal crosses a region boundary, we evaluate its score and regret using the oracles.

For a nonzero direction $d\in E$, define the boundary map $\mathcal B(d)=\widehat\theta+\tau(d)d$, where $\tau(d)=\sup\{t\ge0:S_\lambda(\widehat\theta+td,\widehat\theta)\le\eta\}$. Convexity of $\Psi^*$ and $F_I\succeq0$ make the score nondecreasing along each ray. We bracket the boundary and solve the quadratic equation within each cell, using bisection when a proposed root leaves the bracket.

When $Q_{IK}$ is positive definite on $E$, completing the square in the current score piece gives an ellipsoid. Maximizing the current quadratic regret over that ellipsoid, without the region inequalities, reduces after rescaling to
\[
  \max_{\|w\|_2\le1}\left\{\tfrac12w^\top Mw+b^\top w\right\},
  \qquad (\omega I-M)w=b,\quad
  \omega\ge\lambda_{\max}(M),\quad\|w\|_2=1.
\]
Here $M\succeq0$ and $b$ are the transformed regret coefficients. An eigendecomposition and a scalar search for the multiplier give a proposal $\vartheta$. We map it to $\mathcal B(\vartheta-\widehat\theta)$ and evaluate it with the full oracles. If the proposal does not improve regret, we try the linear support point of the same ellipsoid, followed by a boundary ascent step. For $\delta=\theta-\widehat\theta$, differentiation through the radial map gives
\[
  g_{\rm rad}=g-\frac{g^\top\delta}{s^\top\delta}s.
\]
We precondition it with $H$, project onto $E$, and backtrack after each radial retraction. This last step also applies when the local score curvature is singular, provided $s^\top\delta>0$.

The search starts from $\widehat\theta$ and uses up to four high-regret scenarios from distinct directions as warm starts. At each expansion, it processes the queued point with the largest regret; every third expansion also adds a new boundary direction. Directions that change the nominal active set take priority, followed by training residuals, coordinate directions, and random directions. Candidates are accepted only if they satisfy the full score constraint and improve the pricing objective. Each call allows at most 32 expansions and a search depth of eight.

\begin{algorithm}[htbp]
\caption{Scenario generation for the portfolio QP}
\label{alg:qp-scenario-generation}
\small
\textbf{Input:} $\widehat\theta,H,u,\lambda,\eta$; tolerance $\varepsilon$; time budget $T$; initial search directions.\\
\textbf{Output:} A feasible decision $x$, master lower bound, and any available global pricing bound.
\begin{enumerate}[leftmargin=1.8em,label=\arabic*:,itemsep=2pt,topsep=3pt]
  \item Compute $\widehat x=x_{\widehat\theta}$. If $\eta=0$, return $\widehat x$; otherwise initialize the master and scenario pool with $\widehat\theta$.
  \item Solve \eqref{eq:qp-master} for $x$ and retain its lower bound.
  \item Search for adverse parameters by the boundary search above. Validate their FY scores and add them to the scenario pool.
  \item If a global pricing upper bound for $x$ is available and its gap to the master lower bound is at most $\varepsilon$, return $x$ with that certificate.
  \item Add up to six pool scenarios with $L_\Psi(\theta;x)>R_J+\varepsilon$ to the master. Repeat from step 2 until the time budget is exhausted or four consecutive searches find no violation after at least $2m$ ray probes.
  \item Use the remaining budget to resolve the master against known pool violations. Return the last feasible master decision.
\end{enumerate}
\end{algorithm}

The controlled QP uses $T=1$ second, $\varepsilon=10^{-6}$, and pricing calls of at most 0.15 seconds. Gurobi solves the convex QPs; the final master solve against violated pool scenarios uses tolerance $10^{-7}$ and at most 0.1 seconds. Convergence on the scenario pool does not certify optimality over the full FY set. The evaluation includes all 5,000 decisions across shift levels; 181 runs reached the time limit.

\paragraph{Exact two-asset diagnostic.}
\label{app:two-asset-qp}
\label{app:solver-accuracy}
To assess solver accuracy against an exact solution, we construct a two-asset QP using the simplex data and predictor from Appendix~\ref{app:experiment-simplex}, with $u=0.8$, $\alpha=0.1$, and $\lambda=2$. We scale the Ledoit--Wolf covariance of training returns so that $(1,-1)H(1,-1)^\top$ equals the median absolute predicted return difference on that sample. Calibrating the FY score on the 2,000 observations gives $\eta=0.4648713$.

For $x=(p,1-p)$ and $d=\theta_1-\theta_2$, include the cap in the scalar penalty $\psi(p)=\tfrac12ap^2+bp+c+I_{[1-u,u]}(p)$, where $a=H_{11}-2H_{12}+H_{22}>0$, $b=H_{12}-H_{22}$, and $c=H_{22}/2$. Then
\[
  p_d=\operatorname{clip}_{[1-u,u]}\!\left(\frac{d-b}{a}\right),
  \qquad \psi^*(d)=dp_d-\psi(p_d).
\]
The true and reflected clipping boundaries divide the scalar score into at most five quadratic pieces. Solving their sublevel inequalities gives the full interval $[d_-,d_+]$. Convexity of $\psi^*(d)-dp+\psi(p)$ in $d$ reduces pricing to its two endpoints. For $d_-<d_+$, equalizing their losses yields
\[
  p^{\rm rob}=\frac{\psi^*(d_+)-\psi^*(d_-)}{d_+-d_-}.
\]
The resulting allocation lies in $[1-u,u]$ and minimizes the maximum endpoint loss. For a singleton interval, the robust decision is the oracle decision at that parameter.

We compare the one-second heuristic with exact solutions on 27 prescribed interior, saturated, and boundary-crossing cases and 1,000 evenly spaced simplex test contexts. Exact solutions are used only for evaluation. Table~\ref{tab:solver-accuracy}(a) reports objective error $\varepsilon_{\rm opt}=\rho_U(x^{\rm alg})-R^*(U)$ and decision error $\varepsilon_x=\|x^{\rm alg}-x^{\rm exact}\|_\infty$. Replacing the heuristic decisions by exact solutions changes mean regret and $\operatorname{CVaR}_{95}$ by less than $10^{-8}$, so optimization error does not explain the observed performance differences.

\begin{table}[htbp]
  \centering
  \caption{Exact two-asset QP diagnostics. The gain threshold is $10^{-7}$. Displacement is the absolute change in the first asset's allocation.}
  \label{tab:exact-qp-regions}
  \small
  \begin{tabular}{lrrrr}
    \toprule
    FY set & Contexts & Positive gain & Mean $\mathcal G_{\rm rob}$ & Mean displacement\\
    \midrule
    Within one region & 43 & 0 & $<10^{-15}$ & $<10^{-15}$\\
    Crossing regions & 957 & 919 & 0.005847 & 0.006233\\
    \bottomrule
  \end{tabular}
\end{table}

To examine the movement criterion, we group contexts by whether their FY sets cross optimizer-region boundaries (Table~\ref{tab:exact-qp-regions}). Sets contained in one region retain PTO; crossing a boundary usually, but not always, yields positive gain. This agrees with the active-hull condition, which determines whether the available geometry permits improvement.

\paragraph{Two-asset score ablation and boundary release.}
\label{app:score-ablation}
To isolate the reflected term's effect on active constraints, we recalibrate the three scores at $\alpha=0.05$ using the preceding QP's $H$, cap, predictor, calibration data, and 1,000 test contexts. The thresholds are 0.2238 (nominal regret), 0.6737 (two-gap), and 0.8798 (FY). Exact minimax-regret solutions over the full sets show that only full FY releases binding nominal bounds; two-gap decisions move within the nominal face (Table~\ref{tab:qp-score-ablation}).

\begin{table}[htbp]
\centering
\small
\setlength{\tabcolsep}{4pt}
\caption{Two-asset capped-QP ablation at $\alpha=0.05$. Regret is multiplied by $10^3$. Moved counts changes among 1,000 contexts; Released counts departures from the 840 binding nominal bounds.}
\label{tab:qp-score-ablation}
\begin{tabular}{lrrrrr}
\toprule
Score & Mean & CVaR$_{95}$ & Coverage & Moved & Released\\
\midrule
PTO & 36.548 & 512.941 & -- & 0 & 0\\
Nominal regret & 36.548 & 512.941 & 94.20\% & 0 & 0\\
Two-gap & 37.837 & 552.922 & 94.20\% & 160 & 0\\
Reflected FY & 43.541 & 478.055 & 93.80\% & 998 & 838\\
\bottomrule
\end{tabular}
\end{table}

This boundary release comes with a mean--tail tradeoff: FY lowers CVaR$_{95}$ relative to both PTO and two-gap calibration but increases mean regret.

\paragraph{A controlled prediction-bias example.}
To examine when boundary release improves actual performance, fix $H=I_2$, cap $0.8$, and predicted difference $h=1$, while $D\sim N(0.2,0.2^2)$. PTO assigns weight $p=0.8$ to asset 1; the conditional-mean optimum is $p=0.6$. We set $\alpha=0.05$ and use 2,000 calibration draws and 10,000 independent test realizations at this fixed context.

Two-gap and FY have the same threshold 0.7061, with full effective sets $[-0.140,\infty)$ and $[-0.140,3.177]$, respectively. Reflection bounds the upper ray and moves the allocation toward the conditional-mean optimum. Table~\ref{tab:boundary-bias-ablation} shows lower mean regret and CVaR$_{95}$ at the same empirical coverage. Exact conditional mean regret also falls from 49.942 to 35.149 ($\times10^3$), confirming the benefit under the known distribution.

\begin{table}[htbp]
\centering
\small
\setlength{\tabcolsep}{4pt}
\caption{Controlled boundary-bias example at $\alpha=0.05$: one context and 10,000 test realizations. Regret is multiplied by $10^3$.}
\label{tab:boundary-bias-ablation}
\begin{tabular}{lrrrr}
\toprule
Score & Weight $p$ & Mean & CVaR$_{95}$ & Coverage\\
\midrule
PTO & 0.800 & 50.787 & 170.547 & --\\
Nominal regret & 0.800 & 50.787 & 170.547 & 95.06\%\\
Two-gap & 0.800 & 50.787 & 170.547 & 95.06\%\\
Reflected FY & 0.759 & 35.856 & 138.328 & 95.06\%\\
\bottomrule
\end{tabular}
\end{table}

\paragraph{Global certification in twenty assets.}
We quantify optimization error in twenty assets by solving \eqref{eq:qp-full-pricing} over the full FY set by spatial branch-and-bound in Gurobi 13.0.1, encoding true-oracle complementarity with type-1 special ordered sets. For finite parameter bounds, set $r_0=\min\{1/m,u-1/m\}$. Oracle optimality and the feasible ball around $\mathbf1/m$ in the budget hyperplane give
\[
  S_\lambda(\theta,\widehat\theta)\ge 2r_0\|\theta\|_2
  -\lambda\!\left(\max_j\widehat\theta_j
  -\min_j\widehat\theta_j+\tfrac12\lambda_{\max}(H)u\right),\qquad \theta\in E.
\]
The score constraint $S_\lambda(\theta,\widehat\theta)\le\eta$ therefore bounds every parameter coordinate, and stationarity bounds an optimal choice of dual multipliers. For numerical accuracy, we normalize the score constraint and objective by $\max\{\eta,10^{-3}\}$ and use an absolute pricing tolerance of $10^{-7}$ in the original units.

For all 1,000 test contexts at $(\alpha,\kappa)=(0.1,2)$, we price the heuristic decisions and add pricing scenarios to the master until the reference decisions are certified within $10^{-6}$. Predictions and calibration remain fixed. Runs start from the heuristic lower bounds and feasible scenarios, using one thread with limits of 180 seconds per instance and 60 seconds per pricing call.

For the worst-case regret objective, let $\underline R_J\le R^*(U)$ be the master lower bound and $\overline P(x)\ge\rho_U(x)$ the global pricing upper bound. Then
\[
  0\le \rho_U(x)-R^*(U)
  \le \varepsilon_{\rm cert}(x)
  :=\overline P(x)-\underline R_J.
\]
For $\underline R_J>0$, the relative objective error $[\rho_U(x)-R^*(U)]/R^*(U)$ is bounded above by $\varepsilon_{\rm cert}(x)/\underline R_J$. A lower bound on the absolute error is obtained by subtracting a reference decision's certified upper bound from the regret at a feasible adversarial parameter for $x$. Taking the positive part of this difference and dividing by that same positive upper bound gives a lower bound on the relative error.

Table~\ref{tab:solver-accuracy}(b) shows that all reference decisions attain the tolerance. For the heuristic decisions, relative objective error is below $0.021\%$ in at least $95\%$ of instances and between $0.97\%$ and $0.99\%$ in the worst instance. Independent scalar-projection checks verify feasibility and regret values for all 2,045 adversarial solutions within $10^{-7}$. Replacing heuristic decisions by certified references changes mean regret and $\operatorname{CVaR}_{95}$ by less than $10^{-7}$ in original units, leaving the reported performance unchanged at the displayed precision.

Every reported heuristic policy also satisfies $\overline P(x)\le\eta$, so it retains the calibrated regret threshold despite a potentially nonzero optimality gap.

\paragraph{Pricing sensitivity across settings.}
To probe sensitivity to pricing initialization, we use the first eight test contexts for each combination of five shift levels and four $\alpha$ values. With each heuristic decision fixed, we run a one-second search from 64 fresh Gaussian directions, applying local boundary search to the best eight. The search is independent of the scenario pool and uses no realized test outcomes. Let $\delta_{\rm price}$ be the positive increase in the largest feasible regret found. It is at most $10^{-6}$ in 144 of 160 evaluations (Table~\ref{tab:solver-accuracy}(c)). This measures initialization sensitivity; global optimality is assessed by the preceding certificates.

\begin{table}[htbp]
  \centering
  \caption{Solver accuracy. Panel (a) compares the implemented solver with the exact two-asset solution. Panel (b) reports certified upper bounds $\varepsilon_{\rm cert}$ on the objective gap $\rho_U(x)-R^*(U)$ in twenty assets at $(\alpha,\kappa)=(0.1,2)$. Panel (c) reports increases detected by additional heuristic pricing across settings. All objective values use the original, unscaled units.}
  \label{tab:solver-accuracy}
  \small
  \begin{tabular}{lrrrr}
    \toprule
    \multicolumn{5}{l}{\textit{(a) Exact two-asset comparison}}\\
    Instances & $n$ & Mean $\varepsilon_{\rm opt}$
    & Max $\varepsilon_{\rm opt}$ & Max $\varepsilon_x$\\
    \midrule
    Prescribed cases & 27 & $1.19\times10^{-9}$ & $8.13\times10^{-9}$ & $7.72\times10^{-9}$\\
    Test contexts & 1,000 & $1.19\times10^{-9}$ & $1.21\times10^{-8}$ & $1.11\times10^{-8}$\\
    \midrule
    \multicolumn{5}{l}{\textit{(b) Global twenty-asset certificates}}\\
    Policies & $n$ & Count $\varepsilon_{\rm cert}\le10^{-6}$
    & Mean $\varepsilon_{\rm cert}$ & Max $\varepsilon_{\rm cert}$\\
    \midrule
    Heuristic policy & 1,000 & 919 & $8.48\times10^{-7}$ & $5.67\times10^{-5}$\\
    Certified reference & 1,000 & 1,000 & $4.73\times10^{-7}$ & $9.99\times10^{-7}$\\
    \midrule
    \multicolumn{5}{l}{\textit{(c) Additional twenty-asset pricing}}\\
    $\alpha$ & $n$ & Count $\delta_{\rm price}>10^{-6}$
    & Mean $\delta_{\rm price}$ & Max $\delta_{\rm price}$\\
    \midrule
    0.1 & 40 & 9 & $6.93\times10^{-7}$ & $4.81\times10^{-6}$\\
    0.3 & 40 & 2 & $1.95\times10^{-7}$ & $2.52\times10^{-6}$\\
    0.4 & 40 & 5 & $1.48\times10^{-6}$ & $4.70\times10^{-5}$\\
    0.5 & 40 & 0 & $6.42\times10^{-8}$ & $5.06\times10^{-7}$\\
    \bottomrule
  \end{tabular}
\end{table}

\paragraph{Objective-matched comparison protocol.}
\label{app:objective-matched-portfolio}
For the comparison in Table~\ref{tab:objective-matched-portfolio}, we retain each method's calibrated threshold and the fitted geometries of the residual sets. All four minimax-regret problems use full-set pricing and attain certified global optimality gaps of at most $10^{-6}$ in original regret units.

\paragraph{Sources of the portfolio performance gain.}
\label{app:bias-gain-diagnostic}
To identify the source of the portfolio gain, we apply \eqref{eq:mean-regret-gain} to the fixed policies using the known conditional mean (Table~\ref{tab:bias-gain-decomposition}). FY shifts weight toward underpredicted asset 3 and away from overpredicted asset 7; together they account for 99.62\% of the mean bias-alignment benefit.

\begin{table}[htbp]
\centering
\small
\setlength{\tabcolsep}{4pt}
\caption{Portfolio regret-gain decomposition over 1,000 contexts. Values are multiplied by $10^3$; positive gain means lower FY regret.}
\label{tab:bias-gain-decomposition}
\begin{tabular}{lr}
\toprule
Component & Mean $\times10^3$\\
\midrule
Bias-alignment benefit & 0.300257\\
Nominal opportunity cost (subtracted) & -0.020679\\
Conditional expected gain & \textbf{0.279577}\\
Outcome-noise contribution & 0.003849\\
Realized regret gain & 0.283426\\
\bottomrule
\end{tabular}
\end{table}

The conditional expected gain is positive in all 1,000 contexts and accounts for 98.64\% of the observed mean gain. Realized regret improves in 921 cases and worsens in 79. No nominal bound is released, so the gain comes from adjustment within the original face.

\paragraph{Certificate slack and empirical coverage.}
\label{app:certificate-diagnostic}
To explain the gap between the calibrated threshold and the policy certificate, we globally price the nominal policy for all 1,000 contexts and reuse the certified FY references. Let $x$ be the certified FY reference decision and $\widetilde\theta$ a feasible near-global nominal worst case, with $\overline P(x)$ the global regret upper bound for $x$. The three-gap identity gives
\begin{equation}
\begin{aligned}
 \eta-\overline P(x)
 ={}&[\eta-S_\lambda(\widetilde\theta,\widehat\theta)]
   +\lambda L_\Psi(\widehat\theta;x_{\widetilde\theta})\\
 &+(\lambda-1)L_\Psi(r_\lambda(\widetilde\theta,\widehat\theta);\widehat x)
   +[L_\Psi(\widetilde\theta;\widehat x)-\overline P(x)].
\end{aligned}
\label{eq:certificate-slack-accounting}
\end{equation}
The last term is a certified lower bound on same-set optimization gain. Nominal pricing and FY reference optimality gaps are at most $5.03\times10^{-8}$ and $9.99\times10^{-7}$, respectively; the accounting residual is at most $3.61\times10^{-16}$. Table~\ref{tab:certificate-slack} reports component means and their shares of total mean tightening. The reverse and reflected gaps account for most of the reduction.

\begin{table}[htbp]
\centering
\small
\setlength{\tabcolsep}{4pt}
\caption{Portfolio coverage events on the same 1,000 test outcomes. The target is 90\%; intervals are pointwise 95\% Wilson intervals conditional on the fitted predictor and calibration data.}
\label{tab:certificate-coverage}
\begin{tabular}{lrrc}
\toprule
Event & Count & Coverage & Interval\\
\midrule
Score-set membership & 893 & 89.30\% & $[87.23,91.07]\%$\\
FY regret $\le\eta$ & 1,000 & 100.00\% & $[99.62,100.00]\%$\\
PTO regret within nominal upper bound & 951 & 95.10\% & $[93.58,96.27]\%$\\
FY regret $\le \overline P(x)$ & 950 & 95.00\% & $[93.47,96.19]\%$\\
\bottomrule
\end{tabular}
\end{table}

Table~\ref{tab:certificate-coverage} shows that policy-specific certification removes conservatism from the raw threshold while retaining empirical regret coverage above the nominal target. The certificate also covers 57 outcomes outside the FY set, explaining why regret coverage exceeds score-set coverage.

\begin{figure}[htb]
  \centering
  \includegraphics[width=0.8\linewidth]{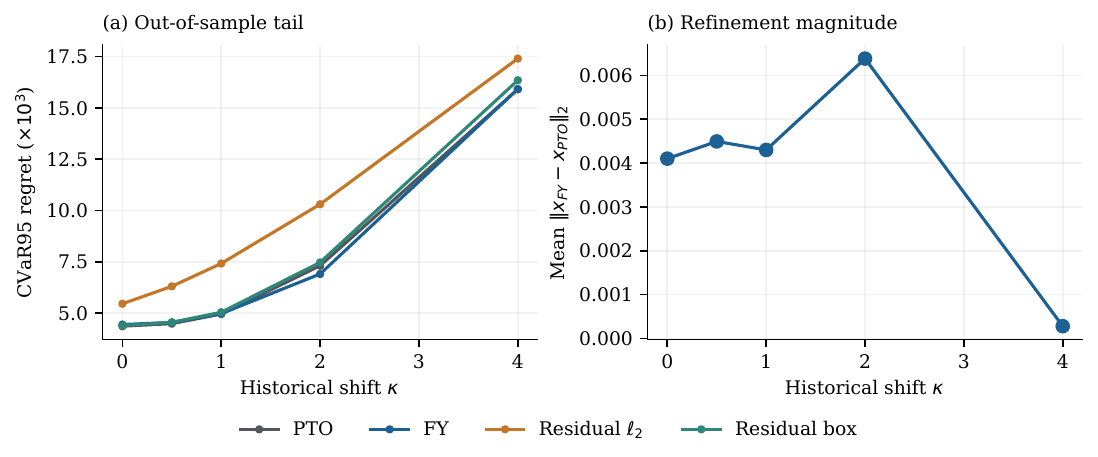}
  \caption{Controlled portfolio QP across historical shifts, with $\alpha=0.1$ and $\lambda=2$. (a) Test $\operatorname{CVaR}_{95}$. (b) Mean Euclidean adjustment from PTO across the same 1,000 contexts per shift.}
  \label{fig:qp-shift-results}
\end{figure}

\paragraph{Additional results and sensitivity.}
\label{app:experiment-sensitivity}
To assess sampling variability at $(\alpha,\kappa)=(0.1,2)$, we use the paired bootstrap protocol above. The mean-regret and CVaR$_{95}$ intervals favor FY over all five baselines (Table~\ref{tab:paired-regret}). To examine sensitivity, we then vary the historical shift and coverage level; within each shift, the predictor, residual geometry, calibration scores, and test contexts remain fixed (Figure~\ref{fig:qp-shift-results}; Table~\ref{tab:qp-alpha-results}).

At $\alpha=0.1$, FY's adjustment and gains peak at $\kappa=2$ and largely disappear at $\kappa=4$. Increasing $\alpha$ reduces the gains at $\kappa=2$, whereas $\alpha=0.3$ or $0.4$ improves performance at $\kappa=4$. FY does not uniformly improve on PTO across the grid: the benefit depends jointly on prediction bias and calibration.

Empirical FY score coverage ranges from 89.3\% to 90.3\% at the 90\% target. At the lower target levels, it falls below nominal by up to 3.9 percentage points. These rates assess the marginal score event in Theorem~\ref{thm:joint-conformal}, separately from comparative decision performance.

\begin{table}[htbp]
  \centering
  \caption{Portfolio QP: paired FY-minus-baseline regret differences with pointwise 95\% bootstrap intervals, multiplied by $10^3$. Negative differences favor FY.}
  \label{tab:paired-regret}
  \footnotesize
  \setlength{\tabcolsep}{4pt}
  \begin{tabular}{lrr}
    \toprule
Reference & Mean difference [95\% interval] & CVaR95 difference [95\% interval]\\
    \midrule
PTO & $-0.283\;[-0.295,-0.271]$ & $-0.403\;[-0.468,-0.333]$\\
Residual $\ell_2$ & $-2.394\;[-2.463,-2.327]$ & $-3.400\;[-3.623,-3.148]$\\
Residual box & $-0.348\;[-0.369,-0.328]$ & $-0.564\;[-0.699,-0.443]$\\
Residual ellipsoid & $-2.385\;[-2.453,-2.318]$ & $-3.386\;[-3.608,-3.135]$\\
KNN RO & $-2.451\;[-2.524,-2.380]$ & $-3.527\;[-3.776,-3.267]$\\
    \bottomrule
  \end{tabular}
\end{table}

\begin{table}[htb]
  \centering
  \caption{Controlled QP across shifts and coverage targets. Each entry is mean regret / $\operatorname{CVaR}_{95}$, multiplied by $10^3$. PTO is invariant to $\alpha$.}
  \label{tab:qp-alpha-results}
\small
\setlength{\tabcolsep}{4.5pt}
\begin{tabular}{rrllll}
\toprule
$\kappa$ & $\alpha$ & PTO & FY & Residual $\ell_2$ & Residual box\\
\midrule
0 & 0.1 & 1.413 / 4.360 & 1.424 / 4.440 & 2.327 / 5.453 & 1.431 / 4.395\\
0 & 0.3 & 1.413 / 4.360 & 1.421 / 4.438 & 2.164 / 5.218 & 1.427 / 4.380\\
0 & 0.4 & 1.413 / 4.360 & 1.415 / 4.402 & 2.111 / 5.146 & 1.425 / 4.378\\
0 & 0.5 & 1.413 / 4.360 & 1.413 / 4.374 & 2.063 / 5.083 & 1.424 / 4.375\\
\addlinespace[3pt]
0.5 & 0.1 & 1.464 / 4.485 & 1.473 / 4.544 & 2.862 / 6.302 & 1.484 / 4.549\\
0.5 & 0.3 & 1.464 / 4.485 & 1.474 / 4.528 & 2.679 / 6.021 & 1.479 / 4.525\\
0.5 & 0.4 & 1.464 / 4.485 & 1.468 / 4.501 & 2.621 / 5.934 & 1.478 / 4.520\\
0.5 & 0.5 & 1.464 / 4.485 & 1.459 / 4.460 & 2.562 / 5.847 & 1.476 / 4.515\\
\addlinespace[3pt]
1 & 0.1 & 1.748 / 4.953 & 1.756 / 4.974 & 3.537 / 7.417 & 1.787 / 5.041\\
1 & 0.3 & 1.748 / 4.953 & 1.758 / 4.950 & 3.342 / 7.114 & 1.779 / 5.013\\
1 & 0.4 & 1.748 / 4.953 & 1.754 / 4.945 & 3.279 / 7.018 & 1.776 / 5.005\\
1 & 0.5 & 1.748 / 4.953 & 1.758 / 4.952 & 3.216 / 6.920 & 1.774 / 4.999\\
\addlinespace[3pt]
2 & 0.1 & 3.172 / 7.307 & 2.888 / 6.904 & 5.282 / 10.304 & 3.236 / 7.468\\
2 & 0.3 & 3.172 / 7.307 & 2.988 / 7.094 & 5.080 / 10.007 & 3.223 / 7.434\\
2 & 0.4 & 3.172 / 7.307 & 3.039 / 7.186 & 5.015 / 9.910 & 3.218 / 7.424\\
2 & 0.5 & 3.172 / 7.307 & 3.103 / 7.300 & 4.940 / 9.799 & 3.215 / 7.414\\
\addlinespace[3pt]
4 & 0.1 & 8.719 / 15.908 & 8.730 / 15.917 & 9.971 / 17.404 & 8.879 / 16.346\\
4 & 0.3 & 8.719 / 15.908 & 8.285 / 15.313 & 9.873 / 17.285 & 8.850 / 16.259\\
4 & 0.4 & 8.719 / 15.908 & 8.161 / 15.167 & 9.835 / 17.239 & 8.840 / 16.229\\
4 & 0.5 & 8.719 / 15.908 & 8.665 / 15.916 & 9.798 / 17.193 & 8.832 / 16.206\\
\bottomrule
\end{tabular}

\end{table}

\clearpage
\subsection{Real Solar-Grid Allocation}
\label{app:experiment-solar}

\paragraph{Data and decision problem.}
To evaluate refinement on real observations, we use the four-substation data from \citet{zhou2026conformalized}: 168 monthly records from January 2011 to December 2024 covering 182 solar installations, with dates and counts but no additional covariates. Upgrade costs and overload penalties equal one, with a budget of two. For monthly count $N_j$ and unupgraded fraction $x_j=1-a_j$, the continuous relaxation is
\begin{equation}
  \min_{x\in\mathcal X}q(N)^\top x,\qquad
  q_j(N)=\frac{1}{1+\exp[-0.5(N_j-\tau_j)]},\qquad
  \mathcal X=\{x\in[0,1]^4:\mathbf1^\top x\ge2\}.
  \label{eq:solar-model}
\end{equation}
The threshold $\tau_j$ is the mean count over the predictor's training period. With $\theta=-q(N)$ and $\Psi=I_{\mathcal X}$, we have $\Reg(x;\theta)=\Psi^*(\theta)-\theta^\top x$. Regret is thus the excess realized smoothed penalty over the hindsight minimum. Expressing the decision through unupgraded fractions retains the parameter-dependent total penalty $\sum_jq_j$. Dropping this term when rewriting the objective as upgrade rewards would change the objective-robust baselines. Calibration and optimization use the parameter domain $\mathbb R^4$.

\paragraph{Chronological protocol.}
To use only past observations for prediction and calibration, we evaluate twelve 24-month windows starting each January from 2012 through 2023. Each uses eight months for fitting the predictor and residual geometry, eight for calibration, and eight for testing, giving 96 test months in May--December of 2013--2024. The predictor is the training mean of $\theta$. We set $\alpha=0.2$, selecting the eighth of eight calibration scores for each method; $\alpha=0.1$ would require the augmented value $+\infty$. This chronological evaluation measures empirical performance; Theorem~\ref{thm:joint-conformal} requires exchangeability of calibration and test pairs.

The box uses the scale learner from Appendix~\ref{app:experiment-baselines} with a constant input. KNN RO uses all eight training observations, so it coincides with the residual ellipsoid under the mean predictor.

\paragraph{Exact FY reformulation.}
To solve the FY problem over its full set, we enumerate the eleven decision vertices $V=\{v\in\{0,1\}^4:\mathbf1^\top v\ge2\}$. Write $\eta=\eta_{\alpha,2}$. For each $v\in V$, let $D_v$ have rows $(u-v)^\top$ for $u\in V\setminus\{v\}$. Its parameter cell is
\begin{equation}
  C_v(\widehat\theta,\eta)=\{\theta:D_v\theta\le0,\ -D_v\theta\le\eta\mathbf1-2D_v\widehat\theta\}.
  \label{eq:solar-cells}
\end{equation}
Under the common prediction-preferred rule, \eqref{eq:lp-fy-cells} gives the FY set as $\bigcup_{v\in V}C_v(\widehat\theta,\eta)$. A cell is empty if and only if $2[\Psi^*(\widehat\theta)-\widehat\theta^\top v]>\eta$. For the remaining cells, put $B_v=[D_v;-D_v]$ and $b_v=[0;\eta\mathbf1-2D_v\widehat\theta]$. Dualizing the linear pricing problem in each cell gives
\begin{equation}
  \begin{aligned}
    \min_{x,t,\{y_v\}}\quad &t\\
    \text{subject to}\quad &x\in\mathcal X,\quad y_v\ge0,\quad
      B_v^\top y_v=v-x,\quad b_v^\top y_v\le t
      \quad\text{for every nonempty }C_v.
  \end{aligned}
  \label{eq:solar-master}
\end{equation}
We include every nonempty cell and screen the others using the stated condition. Solving the primal pricing problems independently on the retained cells certifies all FY decisions within $10^{-7}$ over the full set.

\paragraph{Results and allocation geometry.}
\label{app:solar-geometry}
To assess tail protection, we compare regret and coverage across the chronological windows (Table~\ref{tab:main-solar}). FY lowers CVaR$_{95}$ relative to PTO at a small cost in mean regret. Paired resampling of the twelve test-year blocks gives a 95\% interval below zero for the FY-minus-PTO CVaR$_{95}$ difference; the corresponding FY-minus-$\ell_2$ interval contains zero.

To explain why FY and the residual ball give similar allocations, let $b=\tfrac12\mathbf1$ and $P=I_4-\mathbf1\mathbf1^\top/4$. For a residual ball of radius $r$, the objective-robust problem is $\min_{x\in\mathcal X}\{-\widehat\theta^\top x+r\|x\|_2\}$. Since the fitted coordinates of $\widehat\theta$ are negative, the solution uses the full upgrade budget, $\mathbf1^\top x=2$. Writing $g=P\widehat\theta$, the interior solution on this face is
\begin{equation}
  x_{\ell_2}=b+\frac{g}{\sqrt{r^2-\|g\|_2^2}},
  \qquad r>\|g\|_2,
  \label{eq:solar-l2-center}
\end{equation}
provided this vector lies in $[0,1]^4$. To obtain the expression, substitute $x=b+y$ with $\mathbf1^\top y=0$, reducing the objective to $-g^\top y+r\sqrt{1+\|y\|_2^2}$ plus a constant. Thus, when differences between station predictions are small relative to $r$, the allocation is close to $b$.

For FY, consider the symmetric case $\widehat\theta=-c\mathbf1$, $c>0$, with $0<\eta<2c$. The screening rule retains exactly the six vertices satisfying $\mathbf1^\top v=2$. Choose the orthonormal basis
\[
  Q=\frac12\begin{pmatrix}
  1&1&1\\1&-1&-1\\-1&1&-1\\-1&-1&1
  \end{pmatrix},\qquad Q^\top Q=I_3,\qquad Q^\top\mathbf1=0.
\]
The budget face can be written as $x=b+Qw$ with $\|w\|_1\le1$, and its six vertices correspond to $\pm e_1,\pm e_2,\pm e_3$. For $\theta=-c\mathbf1+Qy$ with $\|y\|_\infty\le\eta/2$, the true and reflected optimizers both lie on this face, giving $S_2(\theta,\widehat\theta)=2\|y\|_\infty$. Conversely, comparison with these six vertices gives $S_2(\theta,\widehat\theta)\ge2\|Q^\top\theta\|_\infty$ throughout the FY set. Together, these observations show that its projection onto the decision-relevant subspace is the cube
\[
  Q^\top \mathcal U_{2,\eta}(\widehat\theta)=\{y:\|y\|_\infty\le\eta/2\}.
\]
Consequently, the two robust criteria on the budget face are
\begin{equation}
  \begin{aligned}
    \rho_{\mathcal U_{2,\eta}(\widehat\theta)}(b+Qw)
      &=\sup_{\|y\|_\infty\le\eta/2}
        \{\|y\|_\infty-y^\top w\}
        =\frac\eta2(1+\|w\|_1),\\
    -\widehat\theta^\top(b+Qw)+r\|b+Qw\|_2
      &=2c+r\sqrt{1+\|w\|_2^2}.
  \end{aligned}
  \label{eq:solar-symmetric-criteria}
\end{equation}
Both criteria are uniquely minimized at $w=0$. For any $x\in\mathcal X$ outside this face, the parameters $-c\mathbf1+Qy$ give FY worst-case regret at least $c(\mathbf1^\top x-2)+(\eta/2)(1+\|Q^\top x\|_1)>\eta/2$; the $\ell_2$ criterion also increases with the unupgraded total. Hence $b$ is the unique global solution of both problems.

To check this symmetry explanation, we replace $\widehat\theta$ by its coordinate mean while holding each window's calibrated thresholds fixed. Both methods then return $b$ in all twelve windows. In the observed data, $\|P\widehat\theta\|_2/r\le0.00962$ and the maximum FY--$\ell_2$ decision distance is 0.00556, consistent with near-symmetry. The training-mean construction helps explain the weak contrasts: centering at $\tau_j$ makes the linear term in $\operatorname{sigmoid}(t)=1/2+t/4+O(t^3)$ average to zero for $t=0.5(N_j-\tau_j)$.

\end{document}